\pdfoutput=1
\documentclass[letterpaper]{article}
\usepackage[preprint]{aaai2027}
\usepackage[hyphens]{url}
\usepackage{graphicx}
\usepackage{natbib}
\usepackage{caption}
\usepackage{algorithm}
\usepackage{algorithmic}

\usepackage{newfloat}
\usepackage{listings}
\DeclareCaptionStyle{ruled}{labelfont=normalfont,labelsep=colon,strut=off}
\floatstyle{ruled}
\newfloat{listing}{tb}{lst}{}
\floatname{listing}{Listing}

\usepackage{booktabs}
\usepackage{amsmath}
\usepackage{amssymb}
\usepackage{multirow}
\usepackage{tabularx}
\usepackage{threeparttable}
\usepackage{mathtools}
\usepackage{xspace}
\usepackage{pifont}

\usepackage{xcolor}
\usepackage{hyperref}
\hypersetup{
    colorlinks=true,
    linkcolor=red,
    citecolor=blue,
    urlcolor=magenta
}
\AtBeginDocument{\setcitestyle{numbers,square}}

\newcommand{\graytxt}[1]{\textcolor{black!55}{#1}}
\newcommand{\method}{\textsc{FlowReasoning}\xspace}
\newcommand{\cmark}{\textcolor{green!60!black}{\ding{51}}}
\newcommand{\xmark}{\textcolor{red!70!black}{\ding{55}}}

\title{\method: Motion-to-Language Framework for Micro-Expression Recognition with LLMs}
\author{
    Minghui~Zhang\textsuperscript{\rm 1,}\equalcontrib,
    Jing~He\textsuperscript{\rm 1,}\equalcontrib,
    Tingting~Li\textsuperscript{\rm 1},
    Shaowen~Yao\textsuperscript{\rm 1},
    Renyang~Liu\textsuperscript{\rm 2,}\thanks{Corresponding author: ryliu@nus.edu.sg.}
}
\affiliations{
    \textsuperscript{\rm 1}School of Software, Yunnan University\\
    \textsuperscript{\rm 2}Institute of Data Science, National University of Singapore\\
}

\begin{document}

\maketitle
\pagestyle{plain}
\thispagestyle{plain}

\begin{abstract}
Micro-expression recognition (MER) requires resolving subtle facial dynamics that are difficult for general-purpose multimodal large language models (MLLMs) to infer directly from onset--apex images, while existing large-model-based methods typically require domain-specific training or adaptation. In this paper, we propose \method, a motion-to-language framework for MER with frozen large language models (LLMs). \method estimates and compensates for dominant global displacement, encodes onset--apex optical flow as structured region-level motion evidence, and incorporates Facial Action Coding System (FACS)-guided reasoning for emotion prediction and motion-referenced explanations. Under the MEGC2019 Composite Database Evaluation protocol, \method achieves \textbf{80.13\%} UF1 and \textbf{79.96\%} UAR on the composite 3DB benchmark. It consistently outperforms direct visual prompting across SMIC, CASME~II, and SAMM, and exceeds the fine-tuned MELLM by \textbf{11.82}/\textbf{9.74} points in UF1/UAR on CASME~II and \textbf{23.45}/\textbf{19.22} points on SAMM. \method also achieves competitive performance relative to several supervised expert models, and evaluations across multiple LLM backends further support its applicability without MER-specific LLM parameter updates.
\end{abstract}

\section{Introduction}\label{sec:introduction}

Micro-expressions are involuntary, low-intensity facial movements that typically last only \(1/25\)--\(1/5\) seconds. Unlike macro-expressions, which are longer, more pronounced, and easier to control, micro-expressions often occur when individuals attempt to suppress or conceal their emotions~\cite{MicroNesT}. They therefore provide useful cues for applications such as mental health assessment, clinical analysis, human--computer interaction, and public safety~\cite{public_safety1_FACS,public_safety2,public_safety3}. In these applications, however, a predicted emotion label alone provides limited insight into the basis of a model's decision. Reliable micro-expression recognition (MER) should also expose observable facial-motion evidence that connects the prediction to local facial movements. Identifying such subtle and transient evidence manually requires specialized expertise, making it difficult to scale to practical applications.

Recent advances in large language models (LLMs) and multimodal large language models (MLLMs)\footnote{In this paper, \emph{LLM} denotes text-only model usage, whereas \emph{MLLM} denotes multimodal model usage with visual inputs. Multimodal backends used only through their textual interface in \method are referred to as LLM backends.} offer strong semantic reasoning and knowledge integration capabilities, providing a potential foundation for moving MER beyond black-box classification. Nevertheless, applying these models directly to MER remains challenging. Direct visual prompting requires MLLMs to infer low-amplitude, localized inter-frame changes from raw images, while language-only LLMs cannot access visual content. Consequently, the key bottleneck is not simply whether large models possess sufficient emotion-related knowledge, but whether subtle facial dynamics can be represented in a form compatible with their reasoning interface~\cite{xiao_luwei_1}.

Existing studies have adapted (M)LLMs to MER through domain-specific instruction tuning or parameter-efficient fine-tuning~\cite{MELLM,DEFTLLM,emotion_qwenvl}. These approaches demonstrate the potential of large-model-based MER, but retain two limitations. First, their dependence on task-specific data and parameter updates incurs additional training costs and restricts their use with closed-source models whose parameters are inaccessible. Second, existing textual motion representations often rely on coarse natural-language summaries or basic motion statistics~\cite{MELLM,DEFTLLM}. Such representations may omit fine-grained displacement components, motion directions, and regional magnitudes that are important for distinguishing subtle micro-expressions. These limitations motivate an input-side alternative: rather than adapting the large model to MER, the relevant facial motion can be explicitly externalized and converted into a structured, language-compatible representation that a frozen model can reason over.

To realize this alternative, we propose \method, a novel motion-to-language framework for MER with frozen LLMs. Rather than updating large-model parameters, \method constructs explicit textual evidence from onset--apex facial motion. Specifically, it first compensates the onset--apex optical flow using a sample-specific global displacement vector, thereby suppressing head-motion interference. The compensated flow is then decoded into structured region-level motion evidence that describes local displacement, direction, and magnitude in numerical and semantic forms. Finally, a reasoning module guided by the Facial Action Coding System (FACS)~\cite{public_safety1_FACS} integrates facial-action knowledge, numerical--semantic alignment, cross-region coordination, and error-tolerant guidance to help the LLM interpret the structured evidence and produce an emotion prediction with a motion-referenced explanation.

Experiments on standard MER benchmarks show that \method achieves competitive recognition performance. It outperforms several lightweight expert baselines~\cite{STSTNet,LAENet} on most evaluated benchmarks and remains competitive with strongly supervised expert models~\cite{Htnet}. It also performs favorably against existing LLM-based MER methods that require domain adaptation~\cite{MELLM}. Experiments across representative open-source and closed-source LLMs further show that the proposed structured motion representation is consistently usable across the evaluated models. These results support the use of a structured motion-to-language interface between low-level facial dynamics and frozen-LLM reasoning. The main contributions of this paper are summarized as follows:

\begin{itemize}

\item We formulate MER with frozen LLMs as a motion-to-language reasoning problem. By transforming fine-grained facial dynamics into structured motion evidence, LLMs can perform robust emotion reasoning without MER-specific parameter updates.

\item We develop a lightweight three-mode adaptive compensation strategy that estimates a sample-specific dominant global displacement vector to reduce interference from rigid head motion. We further design a motion-to-language encoding mechanism that converts subtle onset--apex optical-flow variations into explicit region-level motion evidence for LLM reasoning.

\item We propose a FACS-guided reasoning module that integrates facial-action knowledge, numerical--semantic alignment, cross-region coordination, and error-tolerant guidance to support motion inference and motion-referenced explanations.

\item Extensive experiments on standard MER benchmarks demonstrate that \method achieves competitive recognition performance across diverse open-source and closed-source LLM backends. Ablation studies further show the effectiveness of the proposed compensation, motion encoding, and guided reasoning components.

\end{itemize}

\section{Related Work}

\subsection{Traditional Task-Specific MER Methods}

Early MER studies typically use handcrafted spatiotemporal texture and motion descriptors to capture subtle facial changes. Representative methods include LBP-TOP~\cite{LBP-TOP}, HOOF~\cite{HOOF}, and Bi-WOOF~\cite{BI-WOOF}, which characterize local texture variations and inter-frame optical-flow patterns. With the development of deep learning, task-specific neural networks have become widely used in MER. Methods such as OFF-ApexNet~\cite{OFF-ApexNet}, STSTNet~\cite{STSTNet}, LAENet~\cite{LAENet}, HTNet~\cite{Htnet}, and EMRNet~\cite{EMRNet} improve recognition performance through optical-flow-based representations, multi-stream designs, lightweight networks, or attention-enhanced architectures. However, these methods usually require supervised training on specific MER datasets, and their learned motion representations may remain sensitive to facial alignment errors or rigid head motion, which can obscure subtle micro-expression movements.

To reduce the dependence on annotated micro-expression data, few-shot learning and transfer learning have also been explored. Meta-MMFNet~\cite{Meta-MMFNet} and LightmanNet~\cite{LightmanNet} target low-resource recognition, while Macro-to-Micro Transformation~\cite{Macro-to-micro} and Domain Regeneration~\cite{Domain_Regeneration} use auxiliary data to alleviate distribution discrepancy. Although these methods alleviate data scarcity to some extent, they typically encode motion as implicit model representations. Consequently, traditional MER methods provide effective task-specific motion modeling but do not explicitly expose region-level facial movements as structured, language-compatible evidence.

\subsection{Large-Model-Based MER Methods}

Recent studies have leveraged the strong semantic reasoning and language comprehension capabilities of (M)LLMs for MER by integrating visual motion with linguistic representations. MELLM~\cite{MELLM} constructs MER instruction data, uses an additionally trained MEFlowNet to reduce head-motion interference, converts Region Of Interest (ROI)-level optical flow into structured prompts, and applies LoRA fine-tuning to an open-source LLM. DEFT-LLM~\cite{DEFTLLM} further introduces an expert encoder and data verification mechanism to reduce semantic discrepancies between textual descriptions and physical motion. Despite their progress, these methods primarily follow a training-adaptation paradigm that relies on expert encoders, auxiliary motion-processing networks, or parameter-efficient fine-tuning. Constructing task-specific instruction data and training auxiliary modules require additional annotation, data curation, and computational resources, limiting direct application to frozen or black-box (M)LLMs.

In contrast, \method follows an input-side approach for MER with frozen LLMs. Rather than constructing MER-specific instruction data, training auxiliary expert encoders, or updating LLM parameters, it transforms task-relevant facial dynamics into structured, language-compatible motion evidence. This shift from adapting the model to structuring its input enables frozen LLMs to apply their existing semantic knowledge to MER.

\section{Method}

\begin{figure*}[!t]
    \centering
    \includegraphics[width=\textwidth]{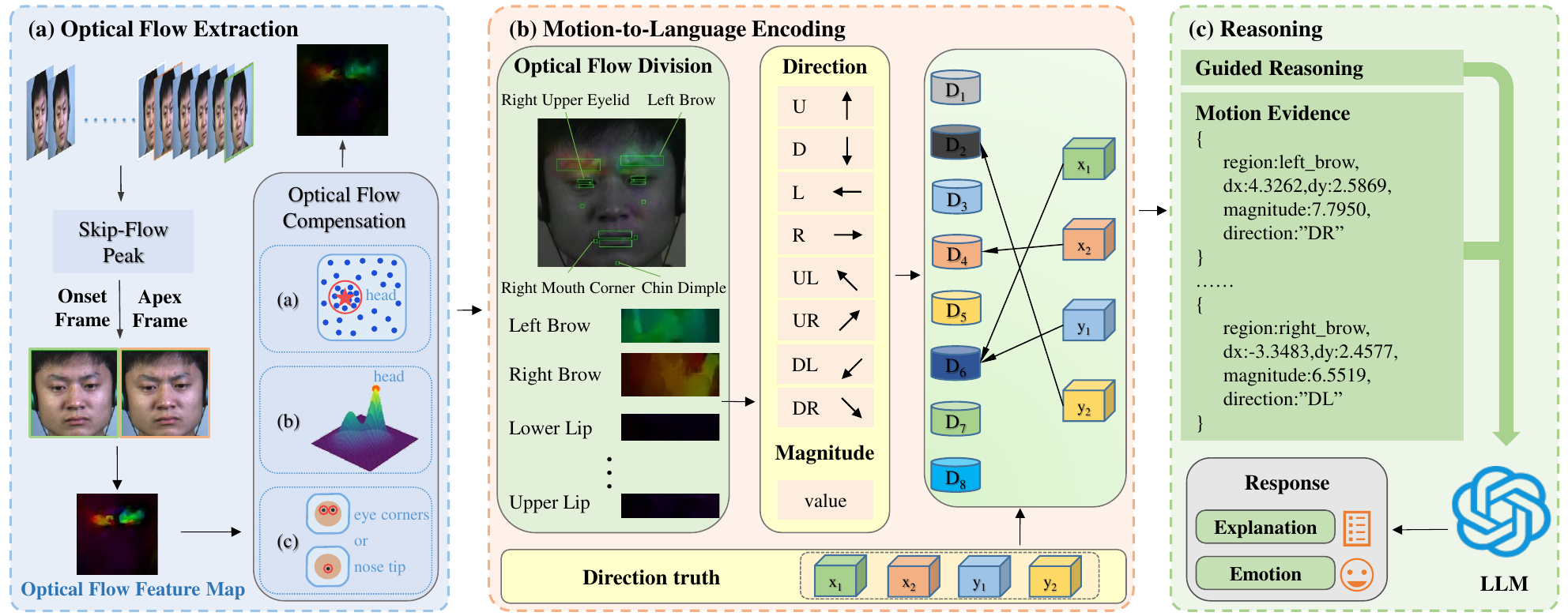}
    \caption{Overview of \method. The framework consists of three stages: (1) Optical Flow Extraction, which computes onset--apex optical flow by mitigating interference from head motion, (2) Motion-to-Language Encoding, which maps compensated flow to facial ROIs and represents regional motion using numerical and semantic descriptors, and (3) FACS-guided Reasoning, which combines the structured motion evidence with facial-action knowledge for MER and explanation generation.}
    \label{fig:framework}
\end{figure*}

\subsection{Problem Definition}

Given a micro-expression video \(V=\{I_t\}_{t=1}^{T}\), where \(I_t\) denotes the facial image in frame \(t\), traditional MER methods typically learn a task-specific mapping \(f_\theta\) from labeled training data to predict an emotion label \(\hat{y}=f_\theta(V)\), where \(\hat{y}\in\mathcal{Y}\). In contrast, we consider an MER setting with a frozen LLM backend, in which no MER-specific LLM training or LLM parameter updates are performed during evaluation.

Specifically, we select the onset frame \(I_o\) and apex frame \(I_a\), extract their subtle facial motion, and convert the compensated region-level optical-flow information into structured motion evidence \(P_m\). The evidence specifies facial-region identities, displacement components, motion magnitudes, and directions. A reasoning prompt \(P_k\), guided by FACS~\cite{public_safety1_FACS}, is further incorporated to connect the low-level motion evidence with emotion-related facial actions. The prediction process is formulated as

\begin{equation}
\hat{y}, e = \mathcal{M}(P_m, P_k), \quad \hat{y} \in \mathcal{Y},
\end{equation}
where \(\mathcal{M}\) denotes a frozen LLM, \(\hat{y}\) is the predicted emotion category, and \(e\) is the generated explanation. The LLM receives only the textual motion evidence and reasoning instructions; neither raw facial images nor optical-flow maps are provided to it. MER is therefore formulated as a motion-to-language reasoning problem in which explicit facial-motion evidence supports emotion inference and explanation generation.

\subsection{\method Overview}

Figure~\ref{fig:framework}(a)–(c) illustrates the main components and the inference procedure of \method. The core goal of \method is to represent subtle facial dynamics in a language-compatible form that can be processed by a frozen LLM. For each micro-expression video \(V\), the framework first localizes the apex frame, computes onset--apex TV-L1 optical flow, and reduces dominant head-motion interference, as shown in Figure~\ref{fig:framework}(a). The motion-to-language encoding module then maps the compensated flow to predefined facial regions and aggregates it into structured motion evidence describing region identity, displacement, magnitude, and direction, as shown in Figure~\ref{fig:framework}(b). Finally, the FACS-guided reasoning module combines the structured evidence with facial-action knowledge and error-tolerant guidance, enabling the frozen LLM to predict an emotion label and generate a motion-referenced explanation, as shown in Figure~\ref{fig:framework}(c).

\subsection{Optical-Flow Feature Extraction}

\textbf{Apex-frame detection.}
For datasets without apex-frame annotations, we detect the apex by measuring compensated facial-motion intensity. This strategy is applied to the SMIC dataset~\cite{SMIC}. Given a sequence \(V=\{I_t\}_{t=1}^{T}\), we follow the common onset--apex modeling protocol~\cite{BI-WOOF,OFF-ApexNet} and use the first frame as the onset frame, denoted as \(I_o=I_1\). To reduce redundant computation while retaining the temporal motion trend, we construct a stride-2 candidate index set \(\mathcal{C}=\{I_3,I_5,\ldots\}\). For each candidate frame \(I_t\), the face is detected and cropped before TV-L1~\cite{TV-L1} optical flow is computed between the onset and candidate frames, denoted as \(F_t=\Phi(I_o,I_t)\). Since head motion tends to induce a shared displacement across facial regions, we use a landmark near the nasal root between the inner eye corners as the reference point \(p_r\). This region is relatively stable under local facial deformation. For candidate-frame scoring, the reference displacement is subtracted from the flow field $\widetilde{F}_t(x)=F_t(x)-F_t(p_r)$. This reference-point compensation is used only to rank candidate apex frames. The final onset--apex flow is subsequently processed by the adaptive compensation strategy described below.

The compensated flow is then aggregated over semantic facial regions $\mathcal{R}=\{R_1,R_2,\ldots,R_N\}$, obtained using MediaPipe FaceMesh~\cite{mediapipe,facemesh}. These regions cover the lips, mouth corners, eyelids, eyebrows, chin, and cheeks. The activation score of candidate frame \(I_t\) is computed as
\begin{equation}
\begin{aligned}
    S_t &= \sum_{j=1}^{N}\frac{1}{|R_j|}\sum_{x\in R_j}
        \sqrt{\widetilde{u}_t(x)^2+\widetilde{v}_t(x)^2},
\end{aligned}
\end{equation}
where \(\widetilde{u}_t\) and \(\widetilde{v}_t\) are the horizontal and vertical components of \(\widetilde{F}_t\). The candidate with the highest aggregated regional activation score is selected as the apex frame:
\begin{equation}
\begin{aligned}
    I_a &= I_{t^*}, \quad
        t^* = \arg\max_{t\in\mathcal{C}} S_t.
\end{aligned}
\end{equation}

\noindent\textbf{Optical flow compensation.}
Fixed-reference compensation may not adequately account for variations in facial structure and motion distribution. We therefore introduce a lightweight adaptive strategy that estimates a sample-specific dominant global displacement directly from the landmark-flow distribution. The underlying assumption is that rigid head motion tends to affect a large portion of the face consistently, whereas micro-expression-related motion is generally localized. Accordingly, the dominant concentration in landmark-flow space is used as an estimate of global displacement, which is then removed to reduce head-motion interference.

The onset and apex frames are first cropped using a common facial window following the maximum-window strategy of Micro\_nest~\cite{MicroNesT}, ensuring spatial correspondence between the two frames. TV-L1 is then applied to the cropped onset--apex pair to compute the final dense optical-flow field:

\begin{equation}
F=\Phi(I_o,I_a).
\end{equation}

We extract 468 landmarks using MediaPipe FaceMesh and sample the corresponding optical-flow vectors:

\begin{equation}
\mathcal{P}=\{p_i\}_{i=1}^{n},
\qquad
p_i=(u_i,v_i),
\qquad
n=468.
\end{equation}

We first identify the maximum-density region \(\mathcal{D}\) within a predefined radius in the two-dimensional landmark-flow space. The number of landmark vectors contained in \(\mathcal{D}\) is used as a confidence indicator for dominant-motion estimation. When \(|\mathcal{D}|\geq k_1\), the cluster contains sufficient support, and its centroid is used as the displacement vector (Max-Center):

\begin{equation}
r=\frac{1}{|\mathcal{D}|}\sum_{p_i\in\mathcal{D}}p_i.
\end{equation}

When \(k_2\leq|\mathcal{D}|<k_1\), the dominant concentration is less pronounced, and direct averaging may be more sensitive to localized facial motion. We therefore estimate the density peak using kernel density estimation (Peak)~\cite{remarks,estimation}:

\begin{equation}
r=\arg\max_z
\frac{1}{nh^d}
\sum_{i=1}^{n}
K\left(\frac{z-p_i}{h}\right),
\end{equation}
where $z$ is a query point in the landmark-flow space, \(p_i\in\mathbb{R}^d\), \(d=2\), and \(K(\cdot)\) is the Gaussian kernel. The bandwidth is determined by Silverman's rule~\cite{silverman} with a shrinkage factor:

\begin{equation}
h_s=\left(\frac{4}{n(d+2)}\right)^{\frac{1}{d+4}}\sigma,
\qquad
h=\max(0.7h_s,\epsilon),
\end{equation}
where
\begin{equation}
\sigma=\frac{1}{d}\sum_{j=1}^{d}\operatorname{std}\left({p_{i,j}}_{i=1}^{n}\right),
\qquad
\epsilon=10^{-3}.
\end{equation}

When \(|\mathcal{D}|<k_2\), the landmark-flow distribution is considered too dispersed for reliable density-based estimation. In this case, the dominant displacement is estimated from anatomically stable landmarks (Anchor). The mean optical flow of the inner eye corners is used when the eyes remain open, whereas the nose tip region is used when eye closure is detected using the Eye Aspect Ratio (EAR)~\cite{EAR}.

The resulting dominant displacement vector \(r\) is subtracted from the dense optical-flow field:
\begin{equation}
\widetilde{F}(x)=F(x)-r.
\end{equation}
The residual field \(\widetilde{F}\) is used as an estimate of local non-rigid facial motion after reducing the dominant global displacement. The predefined radius and dataset-level thresholds \(k_1\) and \(k_2\) are reported in Appendix~\ref{app:Parameter}.

\subsection{Motion-to-Language Encoding}
Dense optical-flow maps are spatially redundant and cannot be directly consumed by text-only LLMs, whereas sparse landmark vectors may omit regional deformation and remain sensitive to landmark localization errors~\cite{xiao_luwei_2}. We therefore encode the compensated facial motion into region-level motion units, each corresponding to a predefined facial region and serving as an evidence unit for subsequent LLM reasoning.

In our implementation, the TV-L1 flow is stored using an HSV-coded representation and decoded into Cartesian displacement components before regional aggregation. The decoded components are subsequently normalized to improve numerical consistency across datasets. For notational simplicity, let \(u(x,y)\) and \(v(x,y)\) denote the normalized horizontal and vertical components of the compensated flow \(\widetilde{F}\), respectively. The HSV representation is used only as an intermediate storage format and is not provided to the LLM.

Each facial region is represented by an expanded rectangular ROI covering its local deformation area. Because the expanded ROI may contain weakly moving or non-informative pixels in addition to expression-related motion, we use motion magnitude to gate the regional aggregation. Specifically,
\begin{equation}
w(x,y) = \operatorname{clip}\left( \frac{m(x,y)}{\max_{(i,j)\in\mathrm{ROI}} m(i,j) + \epsilon},\ 0,\ 1 \right),
\end{equation}
where \(m(x,y) = \sqrt{u(x,y)^2+v(x,y)^2}\) is the compensated-flow magnitude at pixel \((x,y)\), and \(\epsilon\) prevents division by zero.

The representative horizontal and vertical displacements of each ROI are then computed using magnitude-gated spatial averaging:
\begin{equation}
\begin{aligned}
u_{\text{roi}}
=
\frac{1}{|\mathrm{ROI}|}\sum_{(x,y)\in\mathrm{ROI}}w(x,y)u(x,y),
\end{aligned}
\end{equation}
\begin{equation}
\begin{aligned}
v_{\text{roi}}
=
\frac{1}{|\mathrm{ROI}|}\sum_{(x,y)\in\mathrm{ROI}}w(x,y)v(x,y).
\end{aligned}
\end{equation}

Coarse natural-language descriptors like \emph{slight} and \emph{strong} do not precisely represent motion magnitude and may be interpreted differently across LLM backends. We therefore retain numerical displacement and magnitude values in the structured evidence. To avoid cancellation among pixel-level vectors with different directions, the regional magnitude is computed by directly averaging their magnitudes:
\begin{equation}
\begin{aligned}
m_{\mathrm{roi}} = \frac{1}{|\mathrm{ROI}|}\sum_{(x,y)\in\mathrm{ROI}}\sqrt{u(x,y)^2+v(x,y)^2}.
\end{aligned}
\end{equation}

The dominant regional direction is derived from the aggregated displacement components:
\begin{equation}
\begin{aligned}
\theta_{\mathrm{roi}} = \operatorname{atan2}(v_{\text{roi}}, u_{\text{roi}}).
\end{aligned}
\end{equation}

To balance directional resolution and prompt compactness, the continuous angle \(\theta_{\mathrm{roi}}\) is quantized into eight image-plane directions: U, D, L, R, UL, UR, DL, and DR. Each region is then represented as a structured motion-evidence unit:
\begin{equation}
\begin{aligned}
e_{\text{roi}}=\{&
\mathrm{region}:r_{\text{roi}},\;
\mathrm{dx}:u_{\text{roi}},\;
\mathrm{dy}:v_{\text{roi}},\\
&
\mathrm{magnitude}:m_{\mathrm{roi}},\;
\mathrm{direction}:\mathrm{label}(\theta_{\mathrm{roi}})
\},
\end{aligned}
\end{equation}
where \(r_{\text{roi}}\) denotes the corresponding facial region.

Eyelid regions require additional treatment because spontaneous pupil and eye movements may produce strong optical-flow responses unrelated to the target expression. Inspired by LAENet~\cite{LAENet}, we reduce the contribution of the upper and lower eyelid ROIs when the optical-flow magnitude in the pupil region exceeds a predefined threshold. The eye-opening states in the onset and apex frames are further examined to determine whether the eyelid evidence should be retained in the final prompt. The penalty weight and threshold are provided in Appendix~\ref{app:Parameter}.

\subsection{FACS-Guided Reasoning}

Structured regional motion evidence does not by itself specify how individual movements should be associated with facial actions and emotion categories. We therefore implement the FACS-guided reasoning module as a fixed set of instructions that connects the motion evidence with facial-action knowledge. To accommodate residual motion noise and inter-subject variation, the instructions follow an error-tolerant principle. At the reasoning stage, near-zero values and mild deviations from typical motion patterns are treated as uncertain evidence rather than immediate contradictions. The model is instead instructed to consider relative motion strength, directional plausibility, and consistency across anatomically related regions.

The instructions organize inference into three stages: \emph{evidence extraction}, \emph{evidence verification}, and \emph{decision generation}. During \emph{evidence extraction}, the LLM prioritizes regions with relatively prominent motion responses and maps their displacement patterns to candidate facial actions using FACS knowledge. For example, the direction and magnitude of mouth-corner motion may indicate expansion or retraction, while coordinated eyelid and cheek motion may provide evidence associated with activation of the orbicularis oculi.

During \emph{evidence verification}, isolated regional responses are treated cautiously because they may arise from spontaneous facial movements or optical-flow noise. The LLM is therefore instructed to examine whether each candidate facial action is directionally plausible and supported by complementary motion in anatomically related regions.

During \emph{decision generation}, the verified facial-action evidence is mapped to an emotion category. Under the three-class protocol, \emph{Positive} expressions may involve combinations of mouth-corner deformation and smiling-eye evidence, whereas the \emph{Negative} category aggregates several affective subcategories with more diverse regional patterns. \emph{Surprise} is typically associated with a comparatively coordinated configuration involving eyebrow raising, eyelid widening, and downward jaw motion. The prompt therefore requires corroborating evidence across these regions before favoring \emph{Surprise}. When such coordination is absent, the LLM is instructed to reconsider the evidence supporting the alternative \emph{Positive} and \emph{Negative} categories rather than relying on an isolated regional response.

Appendix~\ref{app:algorithm} provides detailed algorithms for apex-frame detection, head-motion compensation, and motion-to-language encoding.

\section{Experiments}

\begin{table*}[!t]
\centering
\small
\renewcommand{\arraystretch}{1.08}
\caption{Performance comparison on SMIC, CASME II, SAMM, and the composite 3DB benchmark. Direct visual-prompting MLLM baselines receive onset--apex frame pairs, whereas our method provides structured textual motion evidence to a frozen LLM. The best and second-best results among large-model-based methods are shown in \textbf{bolded} and \underline{underlined}, respectively. Supervised expert results are shown in gray as task-specific reference points. All values are percentages (\%).}
\label{tab:main_results}
\begin{tabular}{lcccccccc}
\toprule
\multirow{2}{*}{\textbf{Model}}
& \multicolumn{2}{c}{\textbf{3DB}}
& \multicolumn{2}{c}{\textbf{SMIC}}
& \multicolumn{2}{c}{\textbf{CASME II}}
& \multicolumn{2}{c}{\textbf{SAMM}} \\
\cmidrule(lr){2-3} \cmidrule(lr){4-5} \cmidrule(lr){6-7} \cmidrule(lr){8-9}
& UF1 & UAR & UF1 & UAR & UF1 & UAR & UF1 & UAR \\
\midrule

\multicolumn{9}{l}{\textcolor{gray}{\textit{Expert Models}}} \\
\graytxt{STSTNet~\cite{STSTNet}} & \graytxt{73.53} & \graytxt{76.05} & \graytxt{68.01} & \graytxt{70.13} & \graytxt{83.82} & \graytxt{86.86} & \graytxt{65.88} & \graytxt{68.10} \\
\graytxt{LAENet~\cite{LAENet}} & \graytxt{75.68} & \graytxt{74.05} & \graytxt{66.20} & \graytxt{65.23} & \graytxt{91.01} & \graytxt{91.19} & \graytxt{68.14} & \graytxt{66.20} \\
\graytxt{HTNet~\cite{Htnet}} & \graytxt{86.03} & \graytxt{84.75} & \graytxt{80.49} & \graytxt{79.05} & \graytxt{95.32} & \graytxt{95.16} & \graytxt{81.31} & \graytxt{81.24} \\
\graytxt{EMRNet~\cite{EMRNet}} & \graytxt{74.68} & \graytxt{75.46} & \graytxt{65.09} & \graytxt{65.96} & \graytxt{90.74} & \graytxt{89.95} & \graytxt{67.82} & \graytxt{68.97} \\

\midrule
\multicolumn{9}{l}{\textit{Direct Visual-Prompting MLLM Baselines}} \\
Gemini-3.1-Pro-preview~\cite{google_gemini31pro} & 42.92 & 43.78 & 34.46 & 39.21 & 49.43 & 47.66 & 46.64 & 44.38 \\
GPT-5.2~\cite{gpt52} & 29.83 & 29.58 & 26.03 & 27.62 & 37.89 & 34.82 & 29.17 & 23.23 \\
Qwen3.6-Plus~\cite{qwen36plus} & 44.56 & 45.12 & 37.03 & 39.51 & 48.47 & 48.03 & 49.17 & 46.78 \\

\midrule
\multicolumn{9}{l}{\textit{Large-Model Fine-Tuning}} \\
MELLM~\cite{MELLM} & -- & -- & -- & -- & 82.61 & \underline{85.24} & 55.73 & 60.45 \\

\midrule
\multicolumn{9}{l}{\textit{Ours}} \\
Base Prompt & \underline{68.13} & \underline{68.34} & \underline{59.46} & \underline{58.74} & \underline{84.95} & 85.00 & \underline{58.47} & \underline{61.67} \\
\textbf{\method} & \textbf{80.13} & \textbf{79.96} & \textbf{69.14} & \textbf{68.76} & \textbf{94.43} & \textbf{94.98} & \textbf{79.18} & \textbf{79.67} \\

\bottomrule
\end{tabular}
\end{table*}

\subsection{Setup}
\textbf{Datasets and metrics.}
We evaluate \method on SMIC~\cite{SMIC}, CASME II~\cite{CASME_II}, and SAMM~\cite{Samm}, along with the composite 3DB benchmark, which follows the MEGC2019~\cite{MEGC2019} Composite Database Evaluation (CDE) protocol. Following the standard MER evaluation practice, we report unweighted F1-score (UF1) and unweighted average recall (UAR) to account for class imbalance. We further evaluate cross-dataset robustness on MMEW~\cite{MMEW}, with detailed results reported in Appendix~\ref{app:cross_dataset_evaluation_mmew}.

\noindent\textbf{Baselines.}
We compare \method with four groups of methods: The first group consists of supervised expert MER models, including STSTNet~\cite{STSTNet}, LAENet~\cite{LAENet}, HTNet~\cite{Htnet}, and EMRNet~\cite{EMRNet}. These methods serve as task-specific supervised references. The second group consists of direct visual-prompting MLLM baselines, including Qwen3.6-Plus~\cite{qwen36plus}, GPT-5.2~\cite{gpt52}, and Gemini-3.1-Pro-preview~\cite{google_gemini31pro}, which receive onset--apex frame pairs to evaluate whether MLLMs can directly infer subtle facial motion. The third group includes large-model MER methods that require domain-specific parameter updates, including MELLM~\cite{MELLM} and DEFT-LLM~\cite{DEFTLLM}, whose specific five-class evaluation is detailed in Appendix~\ref{app:five_class_results}. The fourth group consists of the \textit{Base Prompt} and the full \method.

\noindent\textbf{Implementation details.}
For prompt-level comparisons, we consider two prompting configurations. The \textit{Base Prompt} contains the task definition and structured motion evidence, whereas the \textit{Full Prompt} additionally incorporates the proposed FACS-guided reasoning. Accordingly, we use \method when referring to the overall approach or its results in general, and use the \textit{Full Prompt} only when explicitly contrasting it with the \textit{Base Prompt}. The same prompt templates are used across datasets and backends under the three-class protocol. During inference, only automatically extracted sample-specific motion evidence is inserted into predefined prompt fields, without manual modification. Unless otherwise specified, we evaluate \method using frozen Qwen3-Max~\cite{qwen3max} ($\text{temperature}=0$, $\text{max\_tokens}=4096$), running on an Intel Core i5-10400F CPU with PyTorch version 2.4.1. Additional implementation details are provided in Appendix~\ref{app:experimental_setup}.

\begin{table*}[!t]
\centering
\small
\renewcommand{\arraystretch}{1.08}
\setlength{\tabcolsep}{2pt}
\caption{Ablation studies on SMIC, CASME II, and SAMM. ``Compensation Strategy'' denotes sample-adaptive head-motion estimation: \cmark indicates the full adaptive strategy that selects among Max-Center, Peak, and Anchor. ``Partial'' indicates the restricted mode combination specified by each variant, and \xmark indicates no compensation. All values are percentages (\%).}
\label{tab:ablation}
\begin{threeparttable}
\begin{tabular}{lccccccccc}
\toprule
\multirow{2}{*}{Method Variant}
& \multirow{2}{*}{Full Prompt}
& \multirow{2}{*}{Compensation Strategy}
& \multirow{2}{*}{Structured Motion Evidence}
& \multicolumn{2}{c}{SMIC}
& \multicolumn{2}{c}{CASME II}
& \multicolumn{2}{c}{SAMM} \\
\cmidrule(lr){5-6} \cmidrule(lr){7-8} \cmidrule(lr){9-10}
& & & & UF1 & UAR & UF1 & UAR & UF1 & UAR \\

\midrule
\textbf{\method} & \cmark & \cmark & \cmark          & \textbf{69.14} & \textbf{68.76} & \textbf{94.43} & \textbf{94.98} & \textbf{79.18} & \textbf{79.67} \\

\midrule
Base w/o Compensation       & \xmark & \xmark & \cmark          & 50.71 & 49.99 & 74.47 & 72.66 & 50.31 & 52.17 \\
Full w/o Compensation       & \cmark & \xmark & \cmark          & 62.98 & 62.33 & 80.42 & 79.05 & 59.99 & 60.41 \\
Base w/ Compensation           & \xmark & \cmark & \cmark          & 59.46 & 58.74 & 84.95 & 85.00 & 58.47 & 61.67 \\

\midrule
Anchor Only                       & \cmark & Partial & \cmark          & 65.78 & 64.47 & 90.68 & 90.23 & 72.77 & 74.74 \\
Anchor + Peak               & \cmark & Partial & \cmark          & 66.19 & 65.18 & 92.90 & 92.90 & 71.15 & 74.93 \\
Anchor + Max-Center         & \cmark & Partial & \cmark          & 68.78 & 68.10 & 93.23 & 92.03 & 74.54 & 76.19 \\

\midrule
Natural Language           & \xmark & \cmark & \xmark          & 57.55 & 57.88 & 78.02 & 76.39 & 54.46 & 59.14 \\

\bottomrule
\end{tabular}
\end{threeparttable}
\end{table*}

\subsection{Main Results}

\noindent\textbf{Comparison with supervised expert models.}
Table~\ref{tab:main_results} compares \method with supervised expert MER models. Among these models, HTNet achieves the strongest overall performance, particularly on 3DB and SMIC. Without LLM parameter updates, \method outperforms STSTNet, LAENet, and EMRNet on most dataset--metric pairs. It also obtains results close to HTNet on CASME II and SAMM.

\noindent\textbf{Comparison with direct visual-prompting MLLMs and Base Prompt.}
The direct visual-prompting baselines require the MLLM to infer subtle motion directly from onset--apex frame pairs. As shown in Table~\ref{tab:main_results}, under this setup, onset--apex images alone do not provide sufficiently explicit motion cues for MER. In contrast, by providing the frozen LLM with structured motion evidence detailing region identity, displacement, magnitude, and direction, the \textit{Base Prompt} already improves substantially over direct visual prompting, indicating the value of this structured representation. However, without the FACS-guided reasoning module, the LLM may not consistently relate numerical motion measurements and residual motion variations to facial-action patterns. This result supports the contribution of FACS-guided reasoning in connecting structured motion evidence with facial-action knowledge and helps the LLM make decisions supported by region-level motion cues.

\noindent\textbf{Comparison with large-model MER adaptation methods.}
MELLM also converts ROI-level optical flow into textual descriptions, but requires MER instruction data, an additionally trained motion-decoupling module, and LoRA-based LLM adaptation. In contrast, \method performs inference using a frozen LLM and an input-side motion-to-language representation. On the two datasets for which MELLM results are available, the \textit{Base Prompt} exceeds MELLM on three of the four reported dataset--metric pairs, despite not using FACS-guided reasoning. The full \method further achieves higher UF1 and UAR on both CASME II and SAMM. These results indicate that structured input-side motion representation and FACS-guided reasoning provide an effective alternative to large-model parameter adaptation. Furthermore, the five-class recognition results in Appendix~\ref{app:five_class_results} confirm that this motion representation remains discriminative under finer-grained emotion partitioning.

\subsection{Cross-backend Applicability}
\begin{figure}[htbp]
  \centering
  \includegraphics[width=\linewidth]{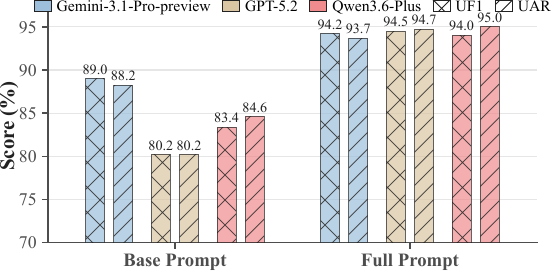}
  \caption{Cross-backend evaluation of the Base Prompt and Full Prompt on CASME II.}
  \label{fig:main_multi_run}
\end{figure}

We further examine whether the same motion-to-language representation and prompt templates can be used across different LLM backends. In addition to the default Qwen3-Max backend, we evaluate GPT-5.2, Gemini-3.1-Pro-preview, and Qwen3.6-Plus. All backends receive the same form of sample-specific structured motion evidence and use fixed prompt templates without backend-specific parameter updates. Figure~\ref{fig:main_multi_run} reports the results on CASME II as a representative example. All evaluated backends can use the proposed structured motion evidence, although their absolute performance differs. The \textit{Full Prompt} also remains effective across different backends, supporting the cross-backend applicability of the proposed input-side representation and reasoning instructions. Complete results on SMIC, SAMM, and CASME II are provided in Appendix~\ref{app:detailed_cross_backend}.

\subsection{Ablation Study}

We conduct ablation studies on SMIC, CASME II, and SAMM to examine the contribution of FACS-guided reasoning, head-motion compensation, the compensation strategy, and the structured motion evidence format. The results are reported in Table~\ref{tab:ablation}.

First, comparing the \textit{Base Prompt} with and without compensation shows that compensation consistently improves recognition performance. Retaining the \textit{Full Prompt} without head-motion compensation improves over the \textit{Base Prompt} without compensation, indicating that FACS-guided reasoning remains useful even when the input motion contains stronger residual interference. Nevertheless, this variant remains below the full \method, showing that reasoning guidance and motion compensation provide complementary benefits. Second, all restricted compensation variants perform below the full three-mode strategy. This result supports selecting among Max-Center, Peak, and Anchor according to the landmark-flow distributions rather than relying on a fixed subset of modes. Third, natural-language evidence is compared with \textit{Base Prompt} + Full Compensation, for which FACS guidance is also disabled. Replacing the structured numerical representation with coarse natural-language descriptions reduces performance across all datasets. This controlled comparison indicates that explicit numerical representation of displacement, magnitude, direction, and region preserves more useful motion information than coarse textual summaries.

Appendix~\ref{app:additional_experiments} provides additional results and analyses, including confusion matrices, SVM-based~\cite{SVM} three-class recognition results, a controlled comparison with the MELLM-style motion representation, apex-frame detection, parameter sensitivity analyses, evaluation with a smaller LLM backend, multi-judge assessment of explanation faithfulness, and representative success and failure cases.

\section{Conclusion}
In this paper, we presented \method, a motion-to-language framework for MER that estimates a sample-specific dominant global displacement vector to reduce interference from rigid head motion, converts compensated onset--apex optical flow into structured region-level evidence, and incorporates FACS-guided reasoning for emotion prediction and motion-referenced explanations. Experiments on SMIC, CASME II, SAMM, and the composite 3DB benchmark show that explicit motion representation substantially outperforms direct visual prompting. Without MER-specific LLM adaptation, \method also achieves competitive performance relative to adapted large-model and supervised MER methods. Ablation and cross-backend evaluations further support the effectiveness of adaptive compensation, structured motion encoding, and FACS-guided reasoning, as well as the applicability of \method across the evaluated LLM backends.
\textbf{Future Work} will improve robustness to residual motion noise and reduce prompt overhead.

\bibliography{references}

@article{MicroNesT,
  author       = {Jing He and
                  Yuanhui Xiao and
                  Han Zhang and
                  Jingwen Cai and
                  Li Cai and
                  Renyang Liu},
  title        = {Micro{\_}NesT: multi-scale attention enhanced micro-expression recognition
                  framework},
  journal      = {Expert Syst. Appl.},
  volume       = {290},
  pages        = {128372},
  year         = {2025}
}

@Book{public_safety1_FACS,
    author = {P. Ekman and W.V. Friesen},
    publisher = {Consulting Psychologists Press},
    title = {Facial action coding system: A technique for the measurement of facial movement},
    year = {1978},
}

@article{public_safety2,
  author={Li, Shan and Deng, Weihong},
  title={Deep facial expression recognition: A survey},
  journal={IEEE transactions on affective computing},
  volume={13},
  pages={1195--1215},
  year={2022}
}

@article{public_safety3,
  author={Lin, Liang and Wang, Song and Yang, Jucheng and Wei, Feng},
  title={A multi-aware graph convolutional network for driver drowsiness detection},
  journal={Knowledge-Based Systems},
  volume={305},
  pages={112643},
  year={2024}
}

@INPROCEEDINGS{MEGC2019,
  author={See, John and Yap, Moi Hoon and Li, Jingting and Hong, Xiaopeng and Wang, Su-Jing},
  title={MEGC 2019 – The Second Facial Micro-Expressions Grand Challenge}, 
  booktitle={2019 14th IEEE International Conference on Automatic Face \& Gesture Recognition (FG 2019)}, 
  pages={1-5},
  year={2019}
}

@article{CASME_II,
  title={CASME II: An improved spontaneous micro-expression database and the baseline evaluation},
  author={Yan, Wen-Jing and Li, Xiaobai and Wang, Su-Jing and Zhao, Guoying and Liu, Yong-Jin and Chen, Yu-Hsin and Fu, Xiaolan},
  journal={PloS one},
  volume={9},
  pages={e86041},
  year={2014}
}

@INPROCEEDINGS{SMIC,
  author={Li, Xiaobai and Pfister, Tomas and Huang, Xiaohua and Zhao, Guoying and Pietikäinen, Matti},
  booktitle={2013 10th IEEE International Conference and Workshops on Automatic Face and Gesture Recognition (FG)}, 
  title={A Spontaneous Micro-expression Database: Inducement, collection and baseline}, 
  year={2013},
  pages={1-6}
}

@ARTICLE{Samm,
  title={Samm: A spontaneous micro-facial movement dataset},
  author={Davison, Adrian K and Lansley, Cliff and Costen, Nicholas and Tan, Kevin and Yap, Moi Hoon},
  journal={IEEE transactions on affective computing},
  volume={9},
  pages={116--129},
  year={2018}
}

@misc{MELLM,
      title={MELLM: A Flow-Guided Large Language Model for Micro-Expression Understanding}, 
      author={Sirui Zhao and Zhengye Zhang and Shifeng Liu and Xinglong Mao and Shukang Yin and Chaoyou Fu and Tong Xu and Enhong Chen},
      year={2025},
      eprint={2505.07007v3},
      archivePrefix={arXiv},
      primaryClass={cs.CV}
}

@misc{DEFTLLM,
      title={DEFT-LLM: Disentangled Expert Feature Tuning for Micro-Expression Recognition}, 
      author={Ren Zhang and Huilai Li and Chao qi and Guoliang Xu and Tianyu Zhou and Wei wei and Jianqin Yin},
      year={2025},
      eprint={2511.10948},
      archivePrefix={arXiv},
      primaryClass={cs.CV}
}

@article{LAENet,
  title={LAENet for micro-expression recognition},
  author={Gan, Yee Siang and Lien, Sung-En and Chiang, Yi-Chen and Liong, Sze-Teng},
  journal={The Visual Computer},
  volume={40},
  pages={585--599},
  year={2024}
}

@article{Htnet,
  title={HTNet for micro-expression recognition},
  author={Wang, Zhifeng and Zhang, Kaihao and Luo, Wenhan and Sankaranarayana, Ramesh},
  journal={Neurocomputing},
  volume={602},
  pages={128196},
  year={2024}
}

@INPROCEEDINGS{STSTNet,
  author={Liong, Sze-Teng and Gan, Y. S. and See, John and Khor, Huai-Qian and Huang, Yen-Chang},
  booktitle={2019 14th IEEE International Conference on Automatic Face \& Gesture Recognition (FG 2019)}, 
  title={Shallow Triple Stream Three-dimensional CNN (STSTNet) for Micro-expression Recognition}, 
  year={2019},
  pages={1-5}
}

@article{EMRNet,
  author       = {Gaqiong Liu and
                  Shucheng Huang and
                  Gang Wang and
                  Mingxing Li},
  title        = {Emrnet: enhanced micro-expression recognition network with attention and distance correlation},
  journal      = {Artif. Intell. Rev.},
  volume       = {58},
  pages        = {176},
  year         = {2025}
}

@article{OFF-ApexNet,
  title={OFF-ApexNet on micro-expression recognition system},
  author={Gan, Yee Siang and Liong, Sze-Teng and Yau, Wei-Chuen and Huang, Yen-Chang and Tan, Lit-Ken},
  journal={Signal Processing: Image Communication},
  volume={74},
  pages={129--139},
  year={2019}
}

@article{Meta-MMFNet,
  author       = {Wenjuan Gong and
                  Yue Zhang and
                  Wei Wang and
                  Peng Cheng and
                  Jordi Gonz{\`{a}}lez},
  title        = {Meta-MMFNet: Meta-learning-based Multi-model Fusion Network for Micro-expression Recognition},
  journal      = {{ACM} Trans. Multim. Comput. Commun. Appl.},
  volume       = {20},
  pages        = {39:1--39:20},
  year         = {2024}
}

@article{LightmanNet,
    author = {Li, Yufei and Yang, Yuxuan and Wang, Jingyao and Qiang, Wenwen},
    journal = {Appl. Soft Comput.},
    title = {Meta-auxiliary learning for micro-expression recognition},
    year = {2026},
    volume = {189},
    pages={114419}
}

@ARTICLE{Domain_Regeneration,
  author={Zong, Yuan and Zheng, Wenming and Huang, Xiaohua and Shi, Jingang and Cui, Zhen and Zhao, Guoying},
  journal={IEEE Transactions on Image Processing}, 
  title={Domain Regeneration for Cross-Database Micro-Expression Recognition}, 
  year={2018},
  volume={27},
  pages={2484-2498},
}

@article{Macro-to-micro,
    title = {Macro-to-micro transformation model for micro-expression recognition},
    journal = {Journal of Computational Science},
    volume = {25},
    pages = {289-297},
    year = {2018},
    author = {Xitong Jia and Xianye Ben and Hui Yuan and Kidiyo Kpalma and Weixiao Meng},
}

@article{LBP-TOP,
  title={Dynamic texture recognition using local binary patterns with an application to facial expressions},
  author={Zhao, Guoying and Pietikainen, Matti},
  journal={IEEE transactions on pattern analysis and machine intelligence},
  volume={29},
  pages={915--928},
  year={2007}
}

@article{BI-WOOF,
  title={Less is more: Micro-expression recognition from video using apex frame},
  author={Liong, Sze-Teng and See, John and Wong, KokSheik and Phan, Raphael C-W},
  journal={Signal Processing: Image Communication},
  volume={62},
  pages={82--92},
  year={2018}
}

@ARTICLE{HOOF,
  author={Happy, S L and Routray, Aurobinda},
  journal={IEEE Transactions on Affective Computing}, 
  title={Fuzzy Histogram of Optical Flow Orientations for Micro-Expression Recognition}, 
  year={2019},
  volume={10},
  pages={394-406},
}

@misc{gpt52,
  title        = {GPT-5.2},
  author       = {{OpenAI}},
  year         = {2025},
  howpublished = {\url{https://openai.com/index/introducing-gpt-5-2}},
  note         = {Accessed: 2026-06-05}
}

@misc{google_gemini31pro,
  title        = {Gemini 3.1 Pro},
  author       = {{Google DeepMind}},
  year         = {2026},
  howpublished = {\url{https://deepmind.google/models/model-cards/gemini-3-1-pro}},
  note         = {Accessed: 2026-06-05}
}

@misc{deepseek_v4,
  title        = {DeepSeek-V4: Towards Highly Efficient Million-Token Context Intelligence},
  author       = {{DeepSeek-AI}},
  year         = {2026},
  howpublished = {\url{https://huggingface.co/deepseek-ai/DeepSeek-V4-Pro}},
  note         = {Accessed: 2026-06-05}
}

@misc{qwen3max,
  title        = {Qwen3-Max: Just Scale it},
  author       = {{Qwen Team}},
  year         = {2025},
  howpublished = {\url{https://qwen.ai/blog?id=qwen3-max}},
  note         = {Accessed: 2026-06-05}
}

@misc{qwen36plus,
  title        = {Qwen3.6-Plus: Towards Real World Agents},
  author       = {{Qwen Team}},
  year         = {2026},
  howpublished = {\url{https://qwen.ai/blog?id=qwen3.6}},
  note         = {Accessed: 2026-06-05}
}

@inproceedings{TV-L1,
  title = {A duality based approach for realtime TV-L1 optical flow},
  author = {Zach, C. and Pock, T. and Bischof, H.},
  booktitle = {Proceedings of the 29th DAGM Conference on Pattern Recognition},
  pages={214--223},
  year={2007}
}

@misc{facemesh,
      title={Real-time Facial Surface Geometry from Monocular Video on Mobile GPUs}, 
      author={Yury Kartynnik and Artsiom Ablavatski and Ivan Grishchenko and Matthias Grundmann},
      year={2019},
      eprint={1907.06724},
      archivePrefix={arXiv},
      primaryClass={cs.CV},
}

@misc{mediapipe,
      title={MediaPipe: A Framework for Building Perception Pipelines}, 
      author={Camillo Lugaresi and Jiuqiang Tang and Hadon Nash and Chris McClanahan and Esha Uboweja and Michael Hays and Fan Zhang and Chuo-Ling Chang and Ming Guang Yong and Juhyun Lee and Wan-Teh Chang and Wei Hua and Manfred Georg and Matthias Grundmann},
      year={2019},
      eprint={1906.08172},
      archivePrefix={arXiv},
      primaryClass={cs.DC},
}

@article{remarks,
  title   = {Remarks on Some Nonparametric Estimates of a Density Function},
  author  = {Rosenblatt, Murray},
  journal = {The Annals of Mathematical Statistics},
  volume  = {27},
  pages   = {832--837},
  year    = {1956}
}

@article{estimation,
  title   = {On Estimation of a Probability Density Function and Mode},
  author  = {Parzen, Emanuel},
  journal = {The Annals of Mathematical Statistics},
  volume  = {33},
  pages   = {1065--1076},
  year    = {1962}
}

@book{silverman,
  author       = {Bernard W. Silverman},
  title        = {Density Estimation for Statistics and Data Analysis},
  publisher    = {Chapman \& Hall},
  year         = {1986}
}

@ARTICLE{MMEW,
  author={Ben, Xianye and Ren, Yi and Zhang, Junping and Wang, Su-Jing and Kpalma, Kidiyo and Meng, Weixiao and Liu, Yong-Jin},
  journal={IEEE Transactions on Pattern Analysis and Machine Intelligence}, 
  title={Video-Based Facial Micro-Expression Analysis: A Survey of Datasets, Features and Algorithms}, 
  year={2022},
  volume={44},
  pages={5826-5846}
}

@inproceedings{emotion_qwenvl, 
    author = {Wang, Yujing and Fang, Ruotong and Huang, Xing and Han, Zhiyuan and Lin, Xiaoqing and Shan, Yuhao and Chen, Tong},
    title = {Emotion-Qwen-VL: A Fully Fine-Tuned Multimodal Large Language Model for Micro-Expression Visual Question Answering},
    year = {2025},
    booktitle = {Proceedings of the 33rd ACM International Conference on Multimedia},
    pages = {13972–13978}
}

@article{Jensen_Shannon,
  author  = {Lin, Jianhua},
  title   = {Divergence Measures Based on the Shannon Entropy},
  journal = {IEEE Transactions on Information Theory},
  year    = {1991},
  volume  = {37},
  pages   = {145--151}
}

@article{wasserstein1,
  author  = {Peyr{\'e}, Gabriel and Cuturi, Marco},
  title   = {Computational Optimal Transport: With Applications to Data Science},
  journal = {Foundations and Trends in Machine Learning},
  year    = {2019},
  volume  = {11},
  pages   = {355--607}
}

@book{wasserstein2,
  title={Optimal Transport: Old and New},
  author={Villani, C{\'e}dric},
  volume={338},
  year={2009},
  publisher={Springer Science \& Business Media},
}

@article{SVM,
  title={Support-Vector Networks},
  author={Corinna Cortes and Vladimir Naumovich Vapnik},
  journal={Machine Learning},
  year={1995},
  volume={20},
  pages={273-297}
}

@inproceedings{EAR,
  author={Soukupov{\'a}, Tereza and {\v{C}}ech, Jan},
  title={Real-Time Eye Blink Detection using Facial Landmarks},
  booktitle={21st Computer Vision Winter Workshop (CVWW)},
  pages={1--8},
  year={2016}
}

@misc{qwen3_7plus,
  title        = {Qwen3.7-Plus: Multimodal Agent Intelligence},
  author       = {{Qwen Team}},
  year         = {2026},
  howpublished = {\url{https://qwen.ai/blog?id=qwen3.7-plus}},
  note         = {Accessed: 2026-12-03}
}

@misc{qwen3_8max,
  title        = {Qwen3.8-Max: A New Bar for Coding and Cowork},
  year         = {2026},
  author       = {{Qwen Team}},
  howpublished = {\url{https://qwen.ai/blog?id=qwen3.8}},
  note         = {Accessed: 2026-12-03}
}

@misc{glm5_3,
  title        = {GLM-5.3: Frontier Coding with Emergent Cyber Capabilities},
  author       = {{Zhipu AI}},
  year         = {2026},
  howpublished = {\url{https://z.ai/blog/glm-5.3}},
  note         = {Accessed: 2026-12-03}
}

@misc{kimi_k3,
  title        = {Kimi K3: Open Frontier Intelligence},
  author       = {{Kimi Team}},
  year         = {2026},
  howpublished = {\url{https://www.kimi.com/blog/kimi-k3}},
  note         = {Accessed: 2026-12-03}
}

@misc{qwen35_35b_a3b,
  title        = {Qwen3.5-35B-A3B},
  author       = {{Qwen Team}},
  year         = {2026},
  howpublished = {\url{https://huggingface.co/Qwen/Qwen3.5-35B-A3B}},
  note         = {Hugging Face Model Card. Accessed: 2026-12-03}
}

@article{xiao_luwei_1,
  title   = {Exploring Cognitive and Aesthetic Causality for Multimodal
             Aspect-Based Sentiment Analysis},
  author  = {Xiao, Luwei and Mao, Rui and Zhao, Shuai and Lin, Qika and
             Jia, Yanhao and He, Liang and Cambria, Erik},
  journal = {IEEE Transactions on Affective Computing},
  volume  = {16},
  pages   = {3248--3265},
  year    = {2025},
}

@article{xiao_luwei_2,
  title   = {Atlantis: Aesthetic-Oriented Multiple Granularities Fusion
             Network for Joint Multimodal Aspect-Based Sentiment Analysis},
  author  = {Xiao, Luwei and Wu, Xingjiao and Xu, Junjie and Li, Weijie
             and Jin, Cheng and He, Liang},
  journal = {Information Fusion},
  volume  = {106},
  pages   = {102304},
  year    = {2024},
}

\appendix
\section*{Appendix Overview}

This appendix provides supplementary material that could not be included in the main paper due to space limitations. The appendix is organized as follows:
\begin{itemize}

\item Appendix~\ref{app:algorithm} presents the complete algorithmic procedures for apex-frame detection, adaptive head-motion compensation, and structured motion evidence generation in the proposed \method.

\item Appendix~\ref{app:Parameter} explains the rationale for and settings of the empirical hyperparameters, including the predefined neighborhood radius and confidence thresholds used to estimate the dominant global displacement vector, as well as the pupil-motion-triggered penalty mechanism used to mitigate non-expression-related eyelid artifacts.

\item Appendix~\ref{app:experimental_setup} details the experimental setup, including dataset distributions, evaluation metrics, and the implementation and evaluation protocols of the auxiliary SVM used for feature validation and hyperparameter selection.

\item Appendix~\ref{app:additional_experiments} presents confusion-matrix analysis, SVM-based three-class recognition results, a controlled comparison with the MELLM-style motion representation, five-class recognition results, apex-frame detection, and sensitivity analyses of the predefined radius, KDE bandwidth, and compensation thresholds. It further reports frozen-LLM validation of the selected thresholds, cross-backend and smaller-backend evaluations, cross-dataset evaluation, multi-judge assessment of explanation faithfulness, and qualitative success and failure cases.

\end{itemize}

\section{Algorithm} \label{app:algorithm}

This section presents the three core algorithms of \method. Algorithm~\ref{alg:skip_flow_peak} detects the apex frame from multi-ROI optical-flow responses. Algorithm~\ref{alg:adaptive_compensation} estimates a sample-specific dominant global displacement vector and subtracts it from the onset--apex optical flow to reduce interference from rigid head motion. Algorithm~\ref{alg:motion_prompt} then converts the compensated optical flow into structured region-level motion evidence. During apex-frame detection, the reference-point compensation in Algorithm~\ref{alg:skip_flow_peak} serves as a computationally efficient provisional step for ranking apex candidates. Once the apex frame has been selected, Algorithm~\ref{alg:adaptive_compensation} applies the full sample-adaptive compensation strategy to the onset--apex optical flow.

\begin{algorithm}[htbp]
\caption{Skip-Flow Peak Apex Detection}
\label{alg:skip_flow_peak}
\textbf{Input:} Micro-expression sequence $V=\{I_t\}_{t=1}^{T}$ \\
\textbf{Output:} Apex frame $I_a$
\begin{algorithmic}[1]
\STATE $I_o\leftarrow I_1$, $\mathcal{C}\leftarrow\{I_3,I_5,\ldots\}$, $S_{\max}\leftarrow -1$
\FOR{$I_t\in\mathcal{C}$}
    \STATE $(\hat{I}_o,\hat{I}_t)\leftarrow \mathrm{UnifiedCrop}(I_o,I_t)$
    \STATE $F_t\leftarrow \mathrm{TV-L1}(\hat{I}_o,\hat{I}_t)$
    \STATE $r_t\leftarrow F_t(p_r)$, $\widetilde{F}_t\leftarrow F_t-r_t$
    \STATE $\mathcal{R}\leftarrow \mathrm{FaceMeshROIs}(\hat{I}_o)$
    \STATE $S_t\leftarrow
    \sum_{R_j\in\mathcal{R}}
    \mathrm{Mean}_{x\in R_j}\left(\|\widetilde{F}_t(x)\|_2\right)$
    \IF{$S_t>S_{\max}$}
        \STATE $S_{\max}\leftarrow S_t$, $I_a\leftarrow I_t$
    \ENDIF
\ENDFOR
\STATE \textbf{return} $I_a$
\end{algorithmic}
\end{algorithm}

\begin{algorithm}[H]
\caption{Sample-Adaptive Head-Motion Compensation}
\label{alg:adaptive_compensation}
\textbf{Input:} Onset frame \(I_o\), apex frame \(I_a\), optical flow \(F\), thresholds \(k_1,k_2\) \\
\textbf{Output:} Compensated optical-flow feature map \(G\)
\begin{algorithmic}[1]
\STATE \(\mathcal{Q}\leftarrow \mathrm{FaceMesh}(I_o)\)
\STATE \(\mathcal{P}\leftarrow \{F(q_i)\mid q_i\in\mathcal{Q}\}\)
\STATE \(\mathcal{D}\leftarrow \mathrm{MaxDensity}(\mathcal{P},\rho=0.05)\)
\IF{\(|\mathcal{D}|\geq k_1\)}
    \STATE \(r\leftarrow \mathrm{Mean}(\mathcal{D})\)
\ELSIF{\(|\mathcal{D}|\geq k_2\)}
    \STATE \(h\leftarrow
    \max\left(
    0.7\left(\frac{n(d+2)}{4}\right)^{-\frac{1}{d+4}}\sigma,
    \epsilon
    \right)\)
    \STATE \(r\leftarrow \mathrm{KDEPeak}(\mathcal{P},h)\)
\ELSE
    \STATE \(e_o,e_a\leftarrow \mathrm{EAR}(I_o),\mathrm{EAR}(I_a)\)
    \STATE \(r\leftarrow F(q_{\mathrm{nose}})\) if either eye state is closed, else
    \(\frac{F(q_{\mathrm{li}})+F(q_{\mathrm{ri}})}{2}\)
\ENDIF
\STATE \(\widetilde{F}(x)\leftarrow F(x)-r,\quad \forall x\)
\STATE \(G\leftarrow \mathrm{HSVEncode}(\widetilde{F})\)
\STATE \textbf{return} \(G\)
\end{algorithmic}
\end{algorithm}

\begin{algorithm}[htbp]
\caption{Structured Motion Evidence Generation}
\label{alg:motion_prompt}
\textbf{Input:} Onset image $I_o$, apex image $I_a$, compensated optical-flow image $G$, predefined maximum motion scale $M_{\max}$ \\
\textbf{Output:} Structured motion evidence set $P_m$
\begin{algorithmic}[1]
\STATE $P_m\leftarrow\emptyset$
\STATE $e_o,e_a\leftarrow \mathrm{EAR}(I_o),\mathrm{EAR}(I_a)$
\STATE $\mathcal{R}\leftarrow \mathrm{BuildROIs}(I_o,e_o,e_a)$
\STATE $(\theta_G,m_G)\leftarrow \mathrm{HSVDecode}(G)$
\STATE $\bar{m}_G\leftarrow
\mathrm{Normalize}(m_G,0,M_{\max})$
\STATE $F\leftarrow
\mathrm{PolarToCartesian}(\bar{m}_G,\theta_G)$
\FOR{each ROI $R_k\in\mathcal{R}$}
    \STATE $(u,v)\leftarrow F|_{R_k}$,\quad
    $m\leftarrow\sqrt{u^2+v^2}$
    \STATE $w\leftarrow
    \mathrm{clip}\left(
    \frac{m}{\max(m)+\epsilon},0,1
    \right)$
    \STATE $u_k\leftarrow\mathrm{Mean}(w\odot u)$,\quad
    $v_k\leftarrow\mathrm{Mean}(w\odot v)$
    \STATE $m_k\leftarrow\mathrm{Mean}(m)$,\quad
    $d_k\leftarrow\mathrm{Direction}(u_k,v_k)$
    \STATE $e_k\leftarrow
    \mathrm{Record}(R_k,u_k,v_k,m_k,d_k)$
    \STATE $P_m\leftarrow
    P_m\cup\{e_k\}$
\ENDFOR
\STATE $m_{\mathrm{pupil}}\leftarrow
\max\{m_k\mid
R_k\in\{\text{left pupil},\text{right pupil}\}\}$
\IF{$m_{\mathrm{pupil}}>4$}
    \STATE $P_m\leftarrow
    \mathrm{PenalizeEyelids}(P_m,0.5)$
\ENDIF
\STATE Remove pupil records from $P_m$
\STATE \textbf{return} $P_m$
\end{algorithmic}
\end{algorithm}

\section{Detailed Parameter Settings}
\label{app:Parameter}

In this section, we detail the rationales and configurations for the empirical hyperparameters used in the head-motion compensation strategy and the motion-to-language encoding mechanism.

\subsection{Head-Motion Compensation Parameters}
The head-motion compensation strategy relies on a predefined search radius and two confidence thresholds (\(k_1\) and \(k_2\)) to robustly identify the dominant global displacement vector.

\noindent\textbf{Predefined Search Radius.}
Although head motion affects the face globally, the three-dimensional geometry of the face introduces slight region-dependent variations in the induced displacements. Consequently, the landmark flow vectors tend to form a compact cluster rather than collapsing to a single point in the two-dimensional flow space. We identify the densest region using a circular neighborhood with radius \(\rho\). This radius controls a trade-off: an excessively small value may fragment globally coherent flow vectors, whereas an excessively large value may absorb expression-related local deformations into the dominant cluster. We calibrate \(\rho\) over a predefined set of candidate values using the sensitivity analysis reported in Appendix~\ref{app:predefined_radius}.

\noindent\textbf{Confidence Thresholds.}
The thresholds \(k_1\) and \(k_2\) determine which of the three compensation modes is used. Max-Center is selected when \(|\mathcal{D}|\geq k_1\), Peak is selected when \(k_2\leq|\mathcal{D}|<k_1\), and Anchor is used when \(|\mathcal{D}|<k_2\). Because micro-expressions involve subtle muscle contractions confined to a small subset of facial regions, we establish these mode-selection thresholds using the highly deformable mouth region as a reference. The mouth region contains a relatively large number of facial-mesh landmarks, and its landmark count therefore provides a reference for estimating how many vectors may deviate from the dominant global-motion cluster because of genuine local deformation.

To determine which datasets can reasonably share the same threshold configuration, we quantitatively compare their landmark-vector distributions. For each dataset, we pool the raw horizontal and vertical displacement components \((d_x,d_y)\) from the shared facial landmarks to construct a common \(64\times64\) two-dimensional histogram. To improve robustness, the histogram range is determined by the \(0.5\)th and \(99.5\)th percentiles of the pooled displacements, thereby excluding extreme outliers, and is expanded by \(6\%\) to mitigate boundary truncation. The two-dimensional histogram is then flattened and normalized to obtain a 4096-bin probability distribution. Given the normalized distributions \(P_A\) and \(P_B\) of datasets \(A\) and \(B\), respectively, we measure their similarity using the Jensen--Shannon (JS) similarity score~\cite{Jensen_Shannon}:
\begin{equation}
S_{\mathrm{JS}}(A,B)
=
1-\operatorname{JSD}_{2}(P_A,P_B),
\end{equation}
where \(\operatorname{JSD}_{2}\) denotes the base-2 Jensen--Shannon divergence. The resulting similarity satisfies \(S_{\mathrm{JS}}\in[0,1]\), with larger values indicating more similar joint landmark-flow vector distributions and thus providing evidence for the use of shared hyperparameter configurations.

We additionally compute a Wasserstein (WS)-based similarity score~\cite{wasserstein1,wasserstein2} from the marginal displacement distributions. Let \(W_1(\cdot,\cdot)\) denote the one-dimensional Wasserstein distance, and let \(s_x\) and \(s_y\) denote the interquartile ranges of the horizontal and vertical displacements pooled across all datasets, respectively. The normalized Wasserstein distance is computed as
\begin{equation}
\overline{W}(A,B)
=
\frac{1}{2}
\left(
\frac{W_1(d_x^A,d_x^B)}{s_x}
+
\frac{W_1(d_y^A,d_y^B)}{s_y}
\right),
\end{equation}
and converted into a similarity score by
\begin{equation}
S_{\mathrm{WS}}(A,B)
=
\exp\left(-\overline{W}(A,B)\right).
\end{equation}
Here, \(S_{\mathrm{WS}}\in(0,1]\), with a larger value indicating more similar marginal landmark-flow vector distributions.

\begin{table}[htbp]
\centering
\small
\setlength{\tabcolsep}{5pt}
\renewcommand{\arraystretch}{1.2}
\caption{Pairwise Jensen--Shannon and Wasserstein similarities between landmark-flow vector distributions. Higher values indicate greater distributional similarity.}
\label{tab:motion_similarity}
\begin{tabular}{llcc}
\toprule
\textbf{Dataset A} & \textbf{Dataset B}
& \textbf{JS Similarity}
& \textbf{WS Similarity} \\
\midrule
CASME II & SMIC  & 0.9127 & 0.7973 \\
CASME II & MMEW  & 0.8957 & 0.5415 \\
\midrule
SAMM     & SMIC  & 0.8754 & 0.7460 \\
SAMM     & MMEW  & 0.8331 & 0.4521 \\
\bottomrule
\end{tabular}
\end{table}

As shown in Table~\ref{tab:motion_similarity}, CASME II~\cite{CASME_II} and SMIC~\cite{SMIC} achieve a JS similarity of \(0.9127\) and a Wasserstein similarity of \(0.7973\). This distributional similarity aligns reasonably with their observed motion characteristics. In both datasets, head motion occurs relatively infrequently and generally produces low-amplitude global displacement. The flow vectors associated with local facial movements remain relatively well separated from the dominant global displacement vector. Moreover, because these non-rigid motion vectors tend to lie farther from the dominant cluster, a cluster with moderate support can still provide a reliable displacement estimate. Therefore, these two datasets can use a shared set of relatively relaxed confidence thresholds. By contrast, SAMM~\cite{Samm} exhibits a higher incidence of spontaneous head motion with substantially larger amplitudes. These pronounced global displacements can easily dominate the optical-flow field, making the subtle, genuine facial-deformation vectors much harder to separate from the dominant global displacement vector. To prevent these subtle expressions from being absorbed into the head-motion estimate under false confidence, we impose stricter thresholds that demand significantly denser cluster support. The exact threshold values are calibrated under the LOSOCV-based procedure described in Appendix~\ref{app:compensation_thresholds}. The calibration selects \((k_1,k_2)=(70,50)\) as the relaxed configuration on CASME II, which is transferred unchanged to SMIC based on their distributional similarity. For SAMM, the corresponding analysis selects the strict configuration \((k_1,k_2)=(130,110)\).

\subsection{Pupil Movement Penalty Settings}
To accurately capture genuine eyelid deformations, accommodate inter-individual facial variations, and ensure robust localization of subtle muscle movements, the construction of motion-evidence units expands the core eyelid landmarks into rectangular ROIs. However, this expansion causes the upper and lower eyelid ROIs to overlap partially with the eye region, where spontaneous eye or pupil movements may produce strong, non-expression-related optical-flow responses~\cite{LAENet}. To explicitly track these pupil dynamics, we utilize the refined MediaPipe FaceMesh~\cite{mediapipe,facemesh} model, which extends the standard 468 facial landmarks with 10 additional iris landmarks (totaling 478 points) for precise pupil localization. Empirical inspection shows that when the pupil-motion magnitude in the HSV-normalized optical-flow representation exceeds the predefined threshold of \(4\), the responses of the overlapping eyelid regions are often substantially inflated, potentially causing the downstream LLM to infer spurious eyelid activations. Whenever this threshold is exceeded, we therefore apply a penalty weight of \(0.5\) to the aggregated horizontal displacement (\(d_x\)), vertical displacement (\(d_y\)), and magnitude of the corresponding upper- and lower-eyelid evidence units. This penalty reduces pupil-induced interference while preserving the directional information and relative responses associated with genuine eyelid movements.

\section{Experimental Setup}
\label{app:experimental_setup}

\subsection{Datasets and Distributions}

We evaluate \method using three widely recognized micro-expression datasets: SMIC~\cite{SMIC}, CASME II~\cite{CASME_II}, and SAMM~\cite{Samm}. To ensure consistency and comparability, we adhere to the methodology recommended by the MEGC2019~\cite{MEGC2019}. Specifically, we employ the CDE protocol, which integrates SMIC, CASME II, and SAMM into a unified dataset (3DB), standardizing emotion labels across all three datasets for micro-expression recognition. Furthermore, to assess the intrinsic discriminative power of the structured motion evidence itself under a finer-grained classification setting, we conduct additional five-class experiments on CASME II (\textit{Disgust, Repression, Others, Positive}, and \textit{Surprise}) and SAMM (\textit{Anger, Contempt, Other, Positive}, and \textit{Surprise}). In these experiments, the LLM relies solely on simple task definitions and the structured motion evidence, without the aid of FACS-guided reasoning module. The SMIC dataset is excluded from this specific evaluation because it lacks official fine-grained category annotations beyond the three standard classes. Beyond the core CDE benchmark, we also perform cross-dataset evaluation on MMEW~\cite{MMEW} to validate the robustness and generalization ability of \method across different subjects, recording conditions, and motion distributions. A detailed summary of all distributions of the datasets is provided in Table~\ref{tab:dataset_distribution}.

\begin{table}[htbp]
\centering
\small
\caption{Sample distributions of the datasets under the three-class protocol.}
\label{tab:dataset_distribution}
\begin{tabular}{lcccc}
\toprule
Dataset & Negative & Positive & Surprise & Total \\
\midrule
SMIC    & 70       & 51       & 43       & 164   \\
CASME II& 88       & 32       & 25       & 145   \\
SAMM    & 92       & 26       & 15       & 133   \\
3DB     & 250      & 109      & 83       & 442   \\
MMEW    & 109      & 36       & 89       & 234   \\
\bottomrule
\end{tabular}
\end{table}
\subsection{Evaluation Metrics}

Following common MER evaluation settings, we use unweighted F1-score (UF1) and unweighted average recall (UAR) as the main metrics, since they are more suitable for imbalanced datasets by assigning equal importance to each class. Accuracy (ACC) is also reported where appropriate.

For each class \(c\), precision, recall, and F1-score are defined as
\begin{equation}
    \begin{aligned}
        P_c &= \frac{TP_c}{TP_c + FP_c},
    \end{aligned}
\end{equation}

\begin{equation}
    \begin{aligned}
        R_c &= \frac{TP_c}{TP_c + FN_c},
    \end{aligned}
\end{equation}

\begin{equation}
    \begin{aligned}
        F1_c &= \frac{2P_cR_c}{P_c + R_c}.
    \end{aligned}
\end{equation}

The overall ACC, UF1, and UAR are computed as:
\begin{equation}
    \begin{aligned}
        \mathrm{ACC} = \frac{\sum_{c=1}^{C} TP_c}{N}.
    \end{aligned}
\end{equation}

UF1 is computed as the average F1-score over all emotion classes:
\begin{equation}
    UF1=\frac{1}{C}\sum_{c=1}^{C}F1_c.
\end{equation}

UAR is defined as the average recall over all classes:
\begin{equation}
    UAR=\frac{1}{C}\sum_{c=1}^{C}R_c,
\end{equation}

where \(TP_c\), \(FP_c\), and \(FN_c\) denote the numbers of true-positive, false-positive, and false-negative samples for class \(c\), respectively. Here, \(C\) denotes the number of emotion categories, and \(N\) denotes the total number of test samples. Under the MEGC2019 CDE protocol, \(C=3\), corresponding to \emph{Negative}, \emph{Positive}, and \emph{Surprise}.

\subsection{SVM-Based Diagnostic Protocol}

To avoid the substantial computational cost of repeated queries necessitated by the inherent response stochasticity of frozen LLM backends, we use a lightweight SVM~\cite{SVM} as an auxiliary proxy for the offline calibration of motion-processing hyperparameters. To isolate the effects of these hyperparameters, the SVM configuration is fixed throughout all analyses. Missing values in the flattened numerical descriptors are replaced with zeros, the resulting features are standardized using z-score normalization, and classification is performed using a sigmoid-kernel SVM with \(C_{\mathrm{SVM}}=2.0\), \(\gamma = \text{scale}\), and \texttt{class\_weight=balanced}. When evaluating a candidate value for a specific motion-processing hyperparameter, only that value is varied; all other front-end settings and data splits remain unchanged.

Because MER datasets are small and do not provide standard validation splits, we adopt the leave-one-subject-out cross-validation (LOSOCV) protocol. In each fold, all data-dependent preprocessing statistics and the SVM classifier are fitted exclusively on the training subjects and then applied to the held-out subject. Candidate configurations are evaluated using UF1 and UAR to account for severe class imbalance. We assess each candidate configuration using two complementary protocols. The \emph{dataset-specific protocol} performs independent LOSOCV within each dataset to minimize cross-domain interference. The \emph{merged-pool protocol} combines label-aligned samples from CASME II, SAMM, and SMIC to assess parameter stability under variation in subjects, recording conditions, and motion distributions. The final configuration is selected according to the UF1-UAR criterion described in the corresponding sensitivity analysis and is subsequently fixed before prompt construction and frozen-LLM evaluation. No LLM outputs are used to select or revise the front-end hyperparameters. The auxiliary SVM is used only during offline calibration; it is not included in the final \method inference pipeline and is not treated as a competing large-model baseline.

\subsection{3DB Evaluation}
Following the composite-database evaluation protocol, the 3DB benchmark integrates label-aligned samples from CASME II, SAMM, and SMIC. For motion preprocessing, the front end leverages the source-dataset identity to apply a predefined compensation configuration: relaxed for CASME II and SMIC, and strict for SAMM. To maintain a rigorous evaluation, the dataset identity is intentionally concealed from the LLM. The inference pipeline is fully automated, injecting only the extracted sample-specific motion evidence into predefined prompts without any manual modification. Finally, all LLM predictions are pooled into a single global confusion matrix, from which the UF1 and UAR metrics are derived.

\section{Additional Experiments}
\label{app:additional_experiments}

\begin{figure*}[t]
    \centering
    \includegraphics[width=\textwidth]{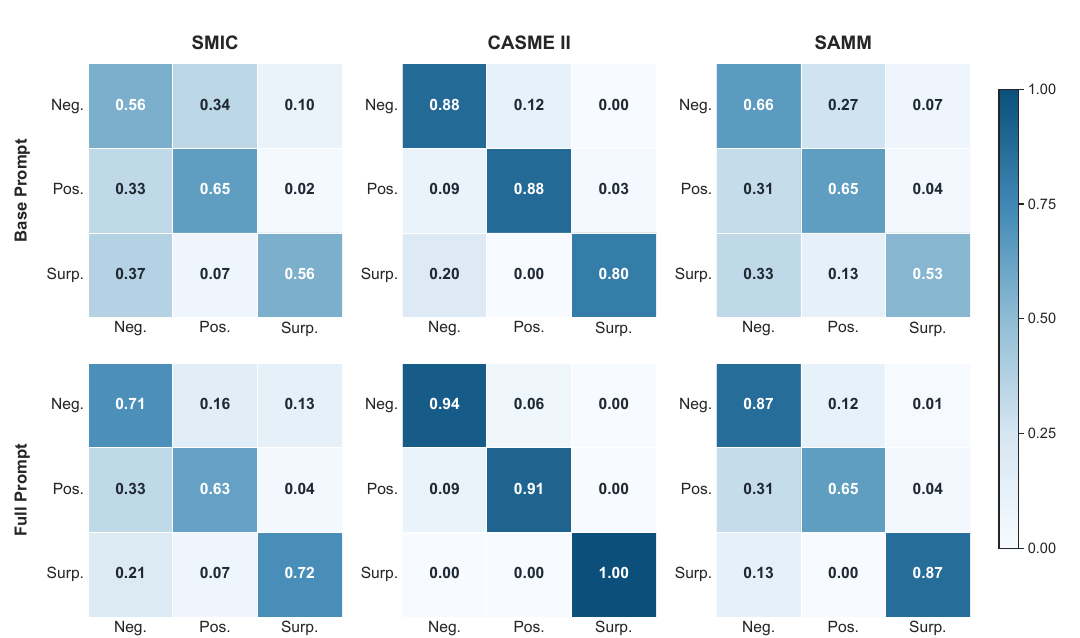}
    \caption{Confusion matrices on the SMIC, CASME II, and SAMM datasets. The top and bottom rows display the evaluation results using the Base Prompt and the Full Prompt, respectively. The emotion labels Neg., Pos., and Surp. denote Negative, Positive, and Surprise.}
    \label{fig:confusion}
\end{figure*}

This section presents additional quantitative results and qualitative analyses of \method. We first compare the confusion matrices obtained with the \textit{Base Prompt} and \textit{Full Prompt}, and then report three-class SVM results to assess the discriminative information contained in the numerical motion representation. We further conduct a controlled comparison with the MELLM-style textual construction to examine the effectiveness of the proposed compact region-level representation, followed by five-class experiments on finer-grained emotion categories. Next, we evaluate the apex-frame detection strategy using SVM-based feature assessment and frozen-LLM inference, and analyze the sensitivity of the neighborhood radius, KDE bandwidth shrinkage factor, and compensation thresholds. A follow-up frozen-LLM experiment on SAMM verifies the effect of the selected threshold configuration. Finally, we investigate cross-backend applicability, compatibility with the smaller Qwen3.5-35B-A3B backend, and cross-dataset robustness on MMEW~\cite{MMEW}. We additionally evaluate explanation faithfulness using multiple high-capacity LLM judges and present representative success and failure cases to illustrate the motion-grounded reasoning process and remaining limitations of \method.

\subsection{Confusion Matrix Analysis}

To analyze the effect of the reasoning module guided by the FACS~\cite{public_safety1_FACS}, we compare the confusion matrices obtained using the \textit{Base Prompt} and \textit{Full Prompt} on SMIC~\cite{SMIC}, CASME II~\cite{CASME_II}, and SAMM~\cite{Samm}. As shown in Figure~\ref{fig:confusion}, the \textit{Full Prompt} generally produces greater concentration along the main diagonal, indicating that FACS-guided reasoning helps the LLM make more accurate class-level decisions from structured motion evidence.

The confusion matrices are normalized by ground-truth class. Therefore, each diagonal entry represents class-wise recall, whereas each off-diagonal entry represents the proportion of samples misclassified into another category. On SMIC, compared with the \textit{Base Prompt}, the \textit{Full Prompt} increases the recalls of \emph{Negative} and \emph{Surprise} from \(0.56\) to \(0.71\) and from \(0.56\) to \(0.72\), respectively. It also reduces the proportion of \emph{Negative} samples misclassified as \emph{Positive} from \(0.34\) to \(0.16\). On CASME II, the \textit{Full Prompt} achieves recalls of \(0.94\), \(0.91\), and \(1.00\) for \emph{Negative}, \emph{Positive}, and \emph{Surprise}, respectively. On SAMM, the recalls of \emph{Negative} and \emph{Surprise} increase from \(0.66\) to \(0.87\) and from \(0.53\) to \(0.87\), respectively. Meanwhile, the proportions of \emph{Surprise} samples misclassified as \emph{Negative} and \emph{Positive} decrease from \(0.33\) to \(0.13\) and from \(0.13\) to \(0.00\), respectively. These reductions in inter-class confusion are consistent with the intended role of the FACS-guided reasoning module, which jointly considers dominant regional responses, facial-action knowledge, cross-region coordination, and error-tolerant guidance. Nevertheless, \emph{Positive} expressions remain challenging on SMIC and SAMM. When the available motion evidence is insufficient, weak or incomplete mouth-corner and smile-related periocular cues may still be confused with subtle \emph{Negative} expressions.

Overall, the confusion matrices provide class-level evidence that the gains achieved by the \textit{Full Prompt} are not limited to aggregate recognition scores. This comparison evaluates the reasoning module as a whole and does not isolate the contribution of each individual instruction component. Instead, the results indicate that their combined guidance helps the LLM translate structured motion evidence into more accurate class-level decisions.

\subsection{SVM-Based Three-Class Results}

To verify that the proposed numerical representation inherently captures discriminative facial dynamics independent of large-model reasoning, we use the numerical motion descriptors underlying the structured motion evidence as input to the fixed SVM~\cite{SVM} diagnostic classifier. This representation converts the onset--apex facial dynamics into a fixed-length feature vector, allowing a conventional classifier to evaluate its category-level separability without directly processing high-dimensional image sequences or relying on the semantic priors of an LLM.

As shown in Table~\ref{tab:all_dataset_results_svm}, despite the absence of LLM cognitive inference and SVM-specific hyperparameter tuning, this lightweight classifier achieves highly robust performance: \(60.98\%\) ACC, \(61.21\%\) UF1, and \(62.56\%\) UAR on SMIC; \(85.52\%\), \(82.74\%\), and \(84.54\%\) on CASME II; and \(65.41\%\), \(57.87\%\), and \(62.98\%\) on SAMM. Rather than competing with state-of-the-art MER methods, these results show that the numerical motion representation contains category-relevant information that can be used by a simple classifier. Consequently, the overall success of \method does not rely solely on the prior knowledge of the frozen LLM, but is fundamentally grounded in the high-quality, discriminative motion evidence extracted at the input level.

\begin{table}[htbp]
\centering
\small
\setlength{\tabcolsep}{5pt}
\renewcommand{\arraystretch}{1.1}
\caption{SVM-based LOSOCV performance obtained using the numerical motion descriptors underlying the structured motion evidence under the merged-pool protocol.}
\label{tab:all_dataset_results_svm}
\begin{tabular}{lccc}
\toprule
\textbf{Dataset} & \textbf{ACC} & \textbf{UF1} & \textbf{UAR} \\
\midrule
3DB      & 70.36\% & 68.28\% & 70.75\% \\
SMIC     & 60.98\% & 61.21\% & 62.56\% \\
CASME II & 85.52\% & 82.74\% & 84.54\% \\
SAMM     & 65.41\% & 57.87\% & 62.98\% \\
\bottomrule
\end{tabular}
\end{table}

\subsection{Comparison with MELLM-Style Motion Representation}
\label{app:mellm_representation}

To examine the effect of structured motion representation, we replace the proposed region-level encoding with the MELLM-style textual construction~\cite{MELLM}. The head-motion compensation procedure, Qwen3.6-Plus~\cite{qwen36plus} backend, \textit{Base Prompt}, and evaluation protocol are kept unchanged.

As shown in Table~\ref{tab:mellm_representation}, the proposed representation improves UF1 and UAR over the MELLM-style construction by \(1.85\) and \(4.52\) percentage points, respectively. Notably, the MELLM-style representation partitions facial motion into 29 ROIs, substantially more than the compact region set used in \method. Excessive spatial partitioning may fragment coherent facial movements and introduce redundant evidence, whereas the proposed construction aggregates anatomically related motion into compact evidence units that facilitate cross-region interpretation by the LLM.

\begin{table}[htbp]
\centering
\caption{Controlled comparison of structured motion representations on CASME II~\cite{CASME_II} using Qwen3.6-Plus~\cite{qwen36plus} and the \textit{Base Prompt}. Values are averages over three runs and are reported as percentages (\%).}
\label{tab:mellm_representation}
\small
\setlength{\tabcolsep}{6pt}
\renewcommand{\arraystretch}{1.1}
\begin{tabular}{lcc}
\toprule
\textbf{Motion Representation} & \textbf{UF1} & \textbf{UAR} \\
\midrule
MELLM-style representation~\cite{MELLM} & 81.51 & 80.09 \\
Proposed representation    & \textbf{83.36} & \textbf{84.61} \\
\bottomrule
\end{tabular}
\end{table}

\subsection{Five-Class Results}
\label{app:five_class_results}

In addition to the commonly used three-class setting in MEGC2019~\cite{MEGC2019}, we further evaluate the proposed motion-to-language interface under dataset-specific five-class settings. To isolate the effectiveness of the motion-to-language interface itself, we report the performance of the \textit{Base Prompt}, which provides the frozen LLM with only a basic task definition and sample-specific structured motion evidence, without the FACS-guided~\cite{public_safety1_FACS} reasoning module or any LLM parameter updates.

As shown in Table~\ref{tab:five_class_results}, the \textit{Base Prompt} achieves competitive five-class recognition performance using only structured motion evidence and a basic task definition. On CASME II~\cite{CASME_II}, it outperforms MELLM~\cite{MELLM} on both UF1 and UAR. Compared with DEFT-LLM~\cite{DEFTLLM}, it achieves a higher UAR while maintaining a comparable UF1, despite requiring neither MER-specific instruction tuning nor large-model parameter updates. The corresponding SAMM~\cite{Samm} results further demonstrate that the same input-side motion-to-language interface can be directly applied to a finer-grained label space, although comparable results from the existing large-model-based methods are unavailable.

\begin{table}[htbp]
\centering
\footnotesize
\setlength{\tabcolsep}{3.5pt}
\renewcommand{\arraystretch}{1.1}
\caption{Five-class MER results on SAMM and CASME II. The Base Prompt contains only the task definition and structured motion evidence, without guided reasoning or large-model parameter updates. \(^{*}\) indicates that the MELLM result is reported by DEFT-LLM~\cite{DEFTLLM}.}
\label{tab:five_class_results}
\begin{tabular}{lcccc}
\toprule
\multirow{2}{*}{\textbf{Method}}
& \multicolumn{2}{c}{\textbf{SAMM}}
& \multicolumn{2}{c}{\textbf{CASME II}} \\
\cmidrule(lr){2-3} \cmidrule(lr){4-5}
& \textbf{UF1} & \textbf{UAR} & \textbf{UF1} & \textbf{UAR} \\
\midrule
MELLM$^{*}$ & -- & -- & 48.49\% & 53.37\% \\
DEFT-LLM    & -- & -- & \textbf{53.49\%} & 57.17\% \\
Base Prompt & 44.73\% & 48.13\% & 50.77\% & \textbf{59.01\%} \\
\bottomrule
\end{tabular}
\end{table}

These results isolate the contribution of the proposed motion-to-language encoding module from the more elaborate FACS-guided reasoning module. Even without guided reasoning, translating subtle facial dynamics into structured language-compatible evidence provides the frozen LLM with a viable informational basis to approach or surpass fine-tuning-based methods on CASME II. This finding supports our central premise that the principal bottleneck lies in making fine-grained facial motion accessible to large-model reasoning: once such evidence is explicitly provided in a compatible format, the existing emotion-related reasoning capabilities of the frozen LLM can be effectively elicited for fine-grained MER.

\subsection{Apex-Frame Detection}

Accurate apex-frame localization is important for constructing informative onset--apex motion evidence. However, SMIC~\cite{SMIC} does not provide frame-level apex annotations, making it impossible to directly measure localization errors against ground-truth apex frames. We therefore assess the detected apex frames through their downstream recognition utility. Specifically, we compare the proposed Skip-Flow Peak strategy with D\&C ROI~\cite{OFF-ApexNet}, while keeping all subsequent motion-processing and classification components unchanged. This evaluation measures the task utility of the selected frames rather than their absolute temporal localization accuracy.

We first conduct an SVM-based~\cite{SVM} evaluation because the fixed and lightweight classifier provides a controlled view of the discriminability of the motion features generated from different apex frames, without introducing the reasoning behavior or prompt sensitivity of large models. As shown in Table~\ref{tab:apex_smic_svm}, Skip-Flow Peak consistently outperforms D\&C ROI under both training-pool protocols. With the SMIC-only pool, Skip-Flow Peak improves ACC, UF1, and UAR by \(6.71\), \(6.21\), and \(6.90\) percentage points, respectively. Because no auxiliary datasets are involved, these gains provide a controlled indication that the apex frames selected by Skip-Flow Peak yield more discriminative onset--apex motion features within SMIC. Under the merged-pool protocol, Skip-Flow Peak continues to improve ACC, UF1, and UAR by \(1.83\), \(1.74\), and \(0.41\) percentage points, respectively. Although the margins are reduced after heterogeneous training samples are introduced, the direction of improvement remains consistent across all three metrics. The results under the two protocols therefore indicate that the advantage of Skip-Flow Peak is not restricted to either a particular within-dataset training split or a single training-pool composition.

\begin{table}[htbp]
\centering
\small
\setlength{\tabcolsep}{3.5pt}
\renewcommand{\arraystretch}{1.1}
\caption{SVM-based LOSOCV evaluation of D\&C ROI and Skip-Flow Peak on SMIC under SMIC-only and merged pool protocols.}
\label{tab:apex_smic_svm}
\begin{tabular}{llccc}
\toprule
\textbf{Training Pool} & \textbf{Apex Detector}
& \textbf{ACC} & \textbf{UF1} & \textbf{UAR} \\
\midrule
SMIC only & D\&C ROI        & 53.66\% & 54.26\% & 54.41\% \\
SMIC only & Skip-Flow Peak  & \textbf{60.37\%} & \textbf{60.47\%} & \textbf{61.31\%} \\
\midrule
Merged    & D\&C ROI        & 59.15\% & 59.47\% & 62.15\% \\
Merged    & Skip-Flow Peak  & \textbf{60.98\%} & \textbf{61.21\%} & \textbf{62.56\%} \\
\bottomrule
\end{tabular}
\end{table}

Having established the feature-level benefit using the controlled SVM classifier, we further examine whether this advantage persists when the resulting motion evidence is provided to a frozen LLM. We compare the two apex detectors under both the \textit{Base Prompt} and \textit{Full Prompt} configurations, while keeping motion compensation, motion-to-language encoding, the large-model backend, and all remaining inference settings unchanged within each comparison. Table~\ref{tab:apex_smic_llm} shows that the advantage observed with the SVM also persists under frozen-LLM inference. With the \textit{Base Prompt}, Skip-Flow Peak improves UF1 and UAR over D\&C ROI by \(2.34\) and \(2.32\) percentage points, respectively. With the \textit{Full Prompt}, the improvements increase to \(9.88\) and \(9.52\) percentage points. These results suggest that Skip-Flow Peak identifies more informative frames for feature extraction, regardless of whether recognition is performed by a conventional classifier or a frozen LLM.

\begin{table}[htbp]
\centering
\small
\setlength{\tabcolsep}{3.5pt}
\renewcommand{\arraystretch}{1.1}
\caption{Frozen-LLM recognition performance on SMIC using apex frames detected by D\&C ROI and Skip-Flow Peak.}
\label{tab:apex_smic_llm}
\begin{tabular}{lcc}
\toprule
\textbf{Apex Detector + Prompt} & \textbf{SMIC UF1} & \textbf{SMIC UAR} \\
\midrule
D\&C ROI + Base Prompt          & 57.12\%           & 56.42\%           \\
Skip-Flow Peak + Base Prompt    & 59.46\%           & 58.74\%           \\
D\&C ROI + Full Prompt          & 59.26\%           & 59.24\%           \\
Skip-Flow Peak + Full Prompt    & \textbf{69.14\%}  & \textbf{68.76\%}  \\
\bottomrule
\end{tabular}
\end{table}

In addition, we further analyze the sensitivity of the candidate-frame interval under the frozen LLM. As shown in Table~\ref{tab:frame_interval_sensitivity}, when the step size is \(2\), that is, when the candidate frame set is constructed as \(\{I_3,I_5,\ldots\}\), the best performance is achieved on SMIC, with UF1 and UAR reaching \(69.14\%\) and \(68.76\%\), respectively. When the step size is \(1\) that introduces more early, low-intensity candidates whose onset-to-candidate flow responses have a lower signal-to-noise ratio, rendering the computed optical flow unable to reliably distinguish true facial motion from background noise. When the step size is \(3\), the candidate frames become too sparse and may skip the true apex-frame, leading to performance degradation.

\begin{table}[htbp]
\centering
\small
\renewcommand{\arraystretch}{1.1}
\caption{Frame interval sensitivity on SMIC. Step denotes the sampling interval used to construct candidate frames for apex-frame detection.}
\label{tab:frame_interval_sensitivity}
\begin{tabular}{lcc}
\toprule
\textbf{Method} & \textbf{SMIC UF1} & \textbf{SMIC UAR} \\
\midrule
Step = 1        & 60.93\%           & 60.01\%           \\
Step = 2        & \textbf{69.14\%}  & \textbf{68.76\%}  \\
Step = 3        & 59.88\%           & 59.30\%           \\
\bottomrule
\end{tabular}
\end{table}

\subsection{Analysis of the Predefined Neighborhood Radius}
\label{app:predefined_radius}

The predefined radius \(\rho\) determines the circular neighborhood used to identify the maximum-density region in the two-dimensional landmark-flow space. This radius directly affects which landmark-flow vectors are regarded as coherent support for estimating the dominant head-motion vector. If \(\rho\) is too small, vectors induced by the global displacement may be divided into multiple local clusters because of facial geometry and optical-flow noise, reducing the confidence of the dominant cluster. Conversely, an excessively large radius may absorb localized expression-related motion into the dominant cluster, thereby biasing the estimated global displacement and increasing the risk of overcompensation.

We use the fixed SVM~\cite{SVM} diagnostic classifier to analyze the sensitivity of radius. Taking the CASME II~\cite{CASME_II} dataset as a representative example, the analysis follows a dataset-specific LOSOCV protocol. We vary \(\rho\) over \(\{0.025,0.05,0.075,0.10\}\), while keeping the compensation thresholds, KDE configuration~\cite{remarks,estimation}, feature-construction procedure, SVM configuration, and LOSOCV splits unchanged.

As shown in Table~\ref{tab:radius_sensitivity_svm}, the intermediate radius \(\rho=0.05\) achieves the best performance among the evaluated values, with \(85.75\%\) UF1 and \(88.16\%\) UAR. Reducing the radius to \(0.025\) decreases UF1 and UAR by \(2.65\) and \(2.67\) percentage points, respectively. This result suggests that an overly small neighborhood may fragment globally coherent displacement vectors and provide insufficient support for dominant global-displacement estimation. Increasing the radius beyond \(0.05\) also degrades performance. At \(\rho=0.075\), UF1 and UAR decrease by \(2.88\) and \(3.14\) percentage points, respectively; at \(\rho=0.10\), the corresponding decreases reach \(6.89\) and \(7.69\) percentage points. These results indicate that a larger neighborhood is more likely to incorporate localized facial-deformation vectors into the maximum-density region, thereby biasing the estimated global displacement. Overall, \(\rho=0.05\) best balances the preservation of support from globally coherent displacement vectors against the exclusion of localized facial deformations. We therefore select \(\rho=0.05\) as the fixed neighborhood radius and keep it unchanged in all subsequent frozen-LLM experiments.

\begin{table}[htbp]
\centering
\small
\setlength{\tabcolsep}{5pt}
\renewcommand{\arraystretch}{1.1}
\caption{SVM-based sensitivity analysis of the predefined neighborhood radius on CASME II under the dataset-specific LOSOCV protocol.}
\label{tab:radius_sensitivity_svm}
\begin{tabular}{ccc}
\toprule
\textbf{Radius \(\rho\)} & \textbf{CASME II UF1} & \textbf{CASME II UAR} \\
\midrule
\(0.025\) & 83.10\%           & 85.49\%           \\
\(0.05\)  & \textbf{85.75\%}  & \textbf{88.16\%}  \\
\(0.075\) & 82.87\%           & 85.02\%           \\
\(0.10\)  & 78.86\%           & 80.47\%           \\
\bottomrule
\end{tabular}
\end{table}

\subsection{Analysis of KDE Bandwidth Shrinkage}

In the moderate-confidence compensation mode, KDE~\cite{remarks,estimation} is used to estimate the dominant density peak in the two-dimensional landmark-flow space, and the location of this peak is taken as the sample-specific head-motion vector. Its bandwidth is defined as

\begin{equation}
h=\max(\alpha h_s,\epsilon),
\end{equation}
where \(h_s\) is determined by Silverman's rule~\cite{silverman}, \(\epsilon\) is a numerical lower bound, and \(\alpha\) is the bandwidth shrinkage factor. The factor \(\alpha\) controls the trade-off between density smoothness and local-mode preservation. A large value produces a smoother density surface and reduces sensitivity to scattered landmark noise, but excessive smoothing may merge nearby modes or shift the estimated peak. In contrast, a small value preserves finer local variations but may produce spurious peaks caused by noisy landmark-flow vectors.

We first use the fixed SVM~\cite{SVM} diagnostic classifier to analyze the sensitivity of \(\alpha\). The shrinkage factor is varied from \(0.5\) to \(0.9\), while the SVM configuration, feature construction procedure, and LOSOCV splits remain unchanged. Taking the CASME II~\cite{CASME_II} dataset as a representative example, we evaluate the stability of the candidate parameters under two complementary protocols. As shown in Table~\ref{tab:kde_bandwidth_svm}, \(\alpha=0.7\) provides the most favorable overall trade-off across the two training-pool protocols. It achieves the highest UF1 and UAR under the merged-pool protocol and the highest UAR under the CASME II-only protocol. Although \(\alpha=0.8\) obtains the highest CASME II-only UF1, its advantage over \(\alpha=0.7\) is only \(0.06\) percentage points, whereas \(\alpha=0.7\) improves UAR by \(0.49\) percentage points and performs better on both metrics under the merged-pool protocol. We therefore select \(\alpha=0.7\) as the final bandwidth shrinkage factor.

\begin{table}[htbp]
\centering
\small
\setlength{\tabcolsep}{3.5pt}
\renewcommand{\arraystretch}{1.1}
\caption{SVM-based sensitivity analysis of the KDE bandwidth shrinkage factor on CASME II under merged-pool and CASME II-only LOSOCV protocols.}
\label{tab:kde_bandwidth_svm}
\begin{tabular}{ccccc}
\toprule
\multirow{2}{*}{\textbf{Factor}}
& \multicolumn{2}{c}{\textbf{Merged Pool}}
& \multicolumn{2}{c}{\textbf{CASME II Only}} \\
\cmidrule(lr){2-3} \cmidrule(lr){4-5}
& \textbf{UF1} & \textbf{UAR}
& \textbf{UF1} & \textbf{UAR} \\
\midrule
\(0.9\) & 81.14\%           & 83.41\%           & 84.49\%           & 86.25\%           \\
\(0.8\) & 81.14\%           & 83.41\%           & \textbf{85.81\%}  & 87.67\%           \\
\(0.7\) & \textbf{82.74\%}  & \textbf{84.54\%}  & 85.75\%           & \textbf{88.16\%}  \\
\(0.6\) & 81.65\%           & 82.47\%           & 85.24\%           & 86.62\%           \\
\(0.5\) & 81.48\%           & 82.76\%           & 85.06\%           & 85.96\%           \\
\bottomrule
\end{tabular}
\end{table}

After determining the optimal bandwidth factor using the fixed SVM diagnostic, we further conduct a parameter sensitivity analysis of the shrinkage factor directly on the frozen LLM. Using CASME II as a representative case, this experiment explicitly verifies whether the parameter preferences observed in the SVM reliably transfer to actual large-model inference. Specifically, all candidate values are evaluated using the complete configuration of \method. This post-selection analysis is conducted only to verify the consistency between the SVM and frozen-LLM results and is not used to revise the selected factor. The large-model backend and all remaining motion-processing and prompting configurations are kept unchanged. Table~\ref{tab:kde_bandwidth_llm} shows that the factor selected by the SVM analysis also yields the best frozen-LLM performance. Specifically, \(\alpha=0.7\) achieves \(94.43\%\) UF1 and \(94.98\%\) UAR. Increasing the factor to \(0.8\) or \(0.9\) reduces both metrics, which is consistent with excessive smoothing weakening the localization of the dominant landmark-flow mode. Reducing it to \(0.6\) or \(0.5\) causes a larger degradation, suggesting that an overly narrow bandwidth makes the density estimate more susceptible to scattered landmark-flow noise and spurious local peaks.

\begin{table}[htbp]
\centering
\small
\setlength{\tabcolsep}{4pt}
\renewcommand{\arraystretch}{1.1}
\caption{Frozen-LLM sensitivity analysis of the KDE bandwidth shrinkage factor on CASME II using the complete \method{} configuration.}
\label{tab:kde_bandwidth_llm}
\begin{tabular}{ccc}
\toprule
\textbf{Factor} & \textbf{CASME II UF1} & \textbf{CASME II UAR} \\
\midrule
\(0.9\) & 92.87\%           & 92.32\%           \\
\(0.8\) & 92.42\%           & 92.31\%           \\
\(0.7\) & \textbf{94.43\%}  & \textbf{94.98\%}  \\
\(0.6\) & 91.26\%           & 90.24\%           \\
\(0.5\) & 90.89\%           & 89.28\%           \\
\bottomrule
\end{tabular}
\end{table}

The consistent preference for \(\alpha=0.7\) across the two SVM training-pool protocols and frozen-LLM inference suggests that the selected factor is not confined to a particular classifier or training-pool composition. Instead, an intermediate bandwidth provides a more reliable estimate of the dominant global displacement vector and produces motion evidence that remains effective for subsequent large-model reasoning.

\subsection{SVM-Based Sensitivity Analysis of Compensation Thresholds}
\label{app:compensation_thresholds}

The confidence thresholds \(k_1\) and \(k_2\) control the switching among the three head-motion estimation modes. Given the maximum-density landmark-flow cluster \(\mathcal{D}\), Max-Center is used when \(|\mathcal{D}|\geq k_1\), Peak is activated when \(k_2\leq|\mathcal{D}|<k_1\), and Anchor estimation is used when \(|\mathcal{D}|<k_2\). Therefore, relatively low thresholds allow density-based estimates to be accepted with fewer supporting landmarks, whereas high thresholds impose a more conservative confidence requirement and invoke the alternative estimation modes more frequently.

We use the fixed SVM~\cite{SVM} diagnostic classifier to analyze the sensitivity of \(k_1\) and \(k_2\). The experiments follow the dataset-specific LOSOCV protocol on CASME II~\cite{CASME_II} and SAMM~\cite{Samm}. For each candidate threshold pair, predefined neighborhood radius, KDE bandwidth, motion-feature construction procedure, SVM configuration, and LOSOCV splits are kept unchanged.

As shown in Table~\ref{tab:compensation_threshold_svm}, CASME II achieves the best performance with \((k_1,k_2)=(70,50)\), reaching \(85.75\%\) UF1 and \(88.16\%\) UAR. Compared with the more permissive configuration \((60,40)\), the selected setting improves UF1 and UAR by \(2.13\) and \(2.10\) percentage points, respectively. Increasing the thresholds to \((80,60)\) also reduces the two metrics, indicating that excessively permissive or conservative mode-switching criteria can both degrade the resulting motion representation. Moreover, directly applying the substantially stricter SAMM configuration \((130,110)\) to CASME II decreases UF1 and UAR by \(3.69\) and \(2.19\) percentage points relative to \((70,50)\). For SAMM, the opposite tendency is observed. Directly transferring the relaxed configuration \((70,50)\) yields only \(55.61\%\) UF1 and \(61.55\%\) UAR, whereas the strict configuration \((130,110)\) increases the two metrics to \(66.21\%\) and \(72.79\%\), corresponding to improvements of \(10.60\) and \(11.24\) percentage points. The neighboring configurations further support this selection. Compared with \((120,100)\), \((130,110)\) improves UF1 and UAR by \(3.20\) and \(3.87\) percentage points, respectively; increasing the thresholds further to \((140,120)\) instead reduces them by \(4.47\) and \(4.25\) percentage points. Therefore, the superiority of \((130,110)\) does not simply result from continually increasing the thresholds but reflects a suitable balance among the three compensation modes.

\begin{table}[htbp]
\centering
\small
\setlength{\tabcolsep}{4.5pt}
\renewcommand{\arraystretch}{1.0}
\caption{SVM-based sensitivity analysis of the compensation thresholds under the dataset-specific LOSOCV protocol.}
\label{tab:compensation_threshold_svm}
\begin{tabular}{lcccc}
\toprule
\textbf{Dataset}
& \textbf{\(k_1\)}
& \textbf{\(k_2\)}
& \textbf{UF1}
& \textbf{UAR} \\
\midrule
\multirow{4}{*}{CASME II}
& \(60\)  & \(40\)  & 83.62\% & 86.06\% \\
& \(\mathbf{70}\)  & \(\mathbf{50}\)
& \textbf{85.75\%} & \textbf{88.16\%} \\
& \(80\)  & \(60\)  & 84.28\% & 85.50\% \\
& \(130\) & \(110\) & 82.06\% & 85.97\% \\
\midrule
\multirow{4}{*}{SAMM}
& \(70\)  & \(50\)  & 55.61\% & 61.55\% \\
& \(120\) & \(100\) & 63.01\% & 68.92\% \\
& \(\mathbf{130}\) & \(\mathbf{110}\)
& \textbf{66.21\%} & \textbf{72.79\%} \\
& \(140\) & \(120\) & 61.74\% & 68.54\% \\
\bottomrule
\end{tabular}
\end{table}

The reciprocal-transfer results provide empirical support for maintaining two distinct threshold configurations. The candidate ranges for \(k_1\) and \(k_2\) were initially informed by an anatomical heuristic based on the landmark density of the highly deformable mouth region. Its landmark count provides a reference scale for the number of flow vectors that may deviate from the dominant global-motion cluster because of localized expression-related motion. This heuristic defines plausible candidate ranges, whereas the final dataset-specific configurations are selected through the preceding sensitivity analysis. Specifically, the relaxed setting \((70,50)\) performs best on CASME II. Its dominant global-motion clusters are sufficiently separable to support density-based estimation under moderate support requirements. Applying excessively strict thresholds would reject otherwise reliable clusters and invoke fallback estimation modes more frequently. By contrast, SAMM benefits from the strict configuration \((130,110)\), which reduces the likelihood that poorly supported clusters are accepted as reliable global-displacement estimates. Increasing the thresholds beyond this setting, however, makes mode selection excessively conservative and reduces performance. Based on these SVM results, we define \((70,50)\) as the relaxed threshold configuration and \((130,110)\) as the strict threshold configuration. The relaxed configuration is selected for CASME II and transferred unchanged to SMIC based on the similarity of their landmark-flow vector distributions. The strict configuration is used for SAMM. Both configurations are fixed before the corresponding frozen-LLM experiments, and no large-model outputs are used for additional threshold selection or revision.

\subsection{Effect of Compensation Thresholds on Frozen-LLM Inference}

The preceding SVM-based~\cite{SVM} sensitivity analysis selects the strict configuration \((k_1,k_2)=(130,110)\) for SAMM~\cite{Samm}. We further use SAMM as a representative case to examine whether this SVM-observed preference transfers to frozen-LLM inference. For comparison, we retain the relaxed configuration \((k_1,k_2)=(70,50)\), which is used for CASME II~\cite{CASME_II} and SMIC~\cite{SMIC}. This comparison is conducted only as a post-selection verification and is not used to revise the thresholds selected by the SVM analysis.

We evaluate both threshold configurations with the \textit{Base Prompt} and \textit{Full Prompt}. The frozen-LLM backend and all components other than the compensation thresholds and prompt configuration are kept unchanged. As shown in Table~\ref{tab:samm_threshold_llm}, the effect of the compensation thresholds depends on how the structured motion evidence is interpreted. Under the \textit{Base Prompt}, replacing the relaxed thresholds with the strict thresholds increases ACC and UF1 by \(2.25\) and \(0.92\) percentage points, respectively, while UAR decreases slightly by \(0.80\) percentage points. The relatively small variations indicate that the \textit{Base Prompt} cannot consistently translate subtle changes in complex cross-regional motion magnitudes into different emotion decisions. In contrast, the \textit{Full Prompt} benefits substantially from the strict configuration. Replacing the relaxed thresholds with the strict thresholds improves ACC, UF1, and UAR by \(10.53\), \(12.00\), and \(7.83\) percentage points, respectively. Under the strict configuration, the \textit{Full Prompt} also outperforms the \textit{Base Prompt} by \(18.05\), \(20.71\), and \(18.00\) percentage points. This contrasting behavior suggests that the stricter compensation criteria preserve cleaner and more coherent cross-regional motion patterns, whose semantic implications can be more effectively exploited through FACS-guided reasoning.

\begin{table}[htbp]
\centering
\small
\setlength{\tabcolsep}{3pt}
\renewcommand{\arraystretch}{1.12}
\caption{Frozen-LLM performance on SAMM under relaxed and strict compensation thresholds. All other components are kept unchanged within each prompt configuration.}
\label{tab:samm_threshold_llm}
\begin{tabular}{llccc}
\toprule
\textbf{Thresholds \((k_1,k_2)\)}
& \textbf{Prompt}
& \textbf{ACC}
& \textbf{UF1}
& \textbf{UAR} \\
\midrule
\multirow{2}{*}{Relaxed \((70,50)\)}
& Base Prompt & 62.41\% & 57.55\% & 62.47\% \\
& Full Prompt & 72.18\% & 67.18\% & 71.84\% \\
\midrule
\multirow{2}{*}{Strict \((130,110)\)}
& Base Prompt & 64.66\% & 58.47\% & 61.67\% \\
& Full Prompt & \textbf{82.71\%} & \textbf{79.18\%}
& \textbf{79.67\%} \\
\bottomrule
\end{tabular}
\end{table}

\begin{figure*}[t]
    \centering
    \includegraphics[width=\textwidth]{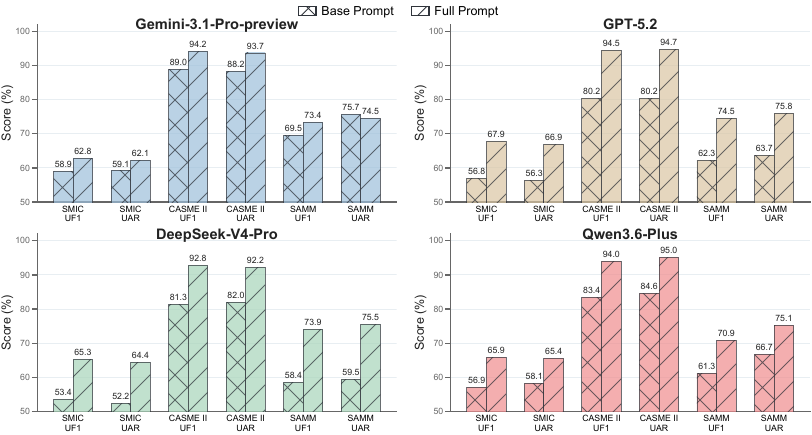}
    \caption{Cross-backend applicability results with Base Prompt and Full Prompt across different LLM backends.}
    \label{fig:all-llm}
\end{figure*}

\subsection{Detailed Cross-backend Applicability}
\label{app:detailed_cross_backend}

To further validate the cross-backend applicability of \method, we conduct generalization experiments on multiple LLM backends, including Gemini-3.1-Pro-preview~\cite{google_gemini31pro}, GPT-5.2~\cite{gpt52}, DeepSeek-V4-Pro~\cite{deepseek_v4}, and Qwen3.6-Plus~\cite{qwen36plus} series models. All experiments follow a unified protocol, without updating the model parameters.

As shown in Figure~\ref{fig:all-llm}, when only \textit{Base Prompt} is used, the models already achieve certain recognition ability based on structured motion evidence, suggesting that converting local facial motion into textual input can itself help LLM understand micro-expression changes. However, after introducing the \textit{Full Prompt}, UF1 improves across all evaluated backend--dataset combinations, while UAR improves in all but one case. This demonstrates that by injecting facial-action knowledge, cross-region coordination, numerical--semantic alignment, and error-tolerant inference into the prompting process, \method substantially enhances micro-expression recognition capability of LLM.

More importantly, despite variations in absolute performance, different model backends exhibit broadly consistent improvement trends, indicating that the improvement is observed across all evaluated LLM backends, despite differences in their absolute performance. Instead, by externalizing motion measurement and prompt-based reasoning, it provides a transferable motion-to-language interface for different LLM backends. These consistent improvements support the cross-backend applicability of the proposed prompting framework.

\begin{figure*}[t]
    \centering
    \includegraphics[width=\textwidth]{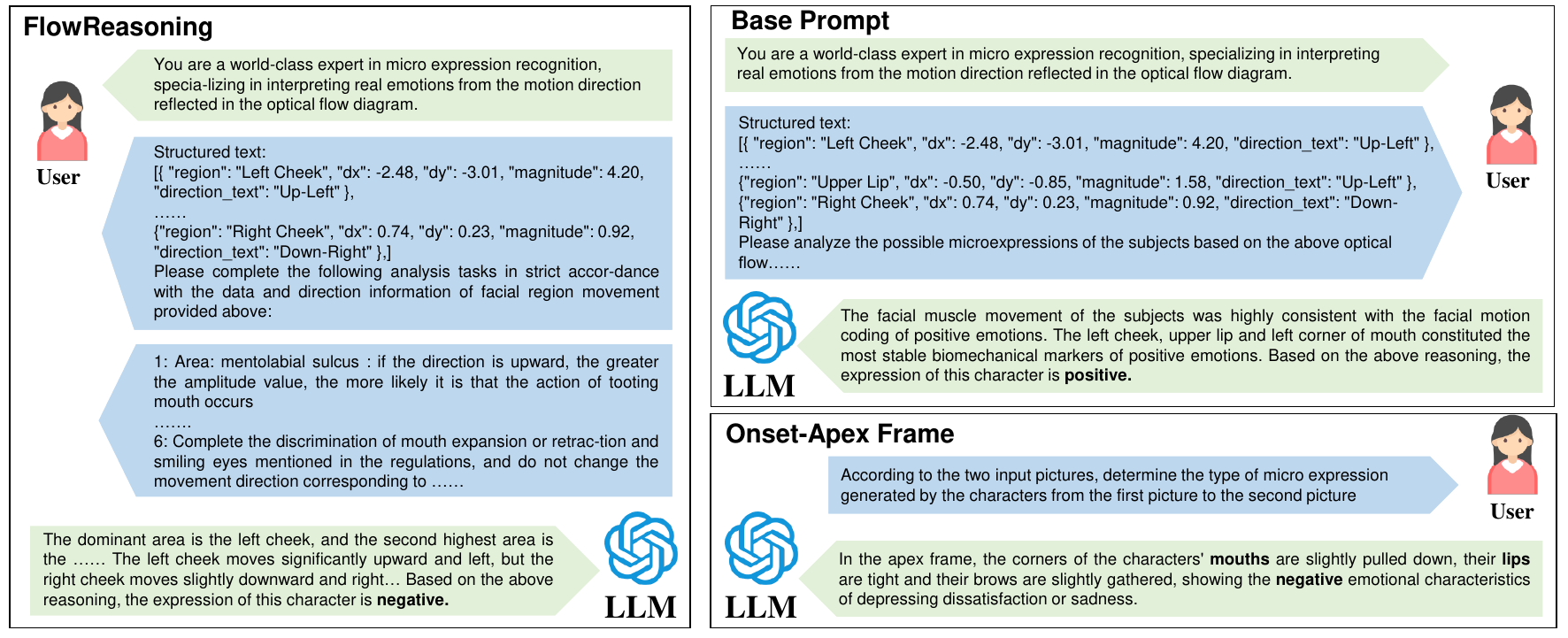}
    \caption{Qualitative comparison of \method, Base Prompt, and direct onset--apex visual prompting. \method produces a correct prediction accompanied by a rationale that references the supplied structured motion evidence. Base Prompt misinterprets the same evidence, while direct visual prompting predicts the correct category but provides a less motion-aligned explanation.}
    \label{fig:example}
\end{figure*}

\subsection{Evaluation with a Smaller LLM Backend}
\label{app:smaller_llm}

To evaluate the scalability of the proposed motion interface, we additionally test Qwen3.5-35B-A3B~\cite{qwen35_35b_a3b} using the \textit{Base Prompt}, which contains only the task definition and structured motion evidence. The motion-processing pipeline, prompt template, compensation configurations, and output parsing procedure remain unchanged, with only the LLM backend replaced.

As shown in Table~\ref{tab:smaller_llm}, Qwen3.5-35B-A3B achieves meaningful recognition performance across all three datasets using the \textit{Base Prompt}, demonstrating that the structured motion interface is applicable to smaller LLMs. The performance variation across backends further indicates that the LLM actively interprets the supplied evidence and that recognition depends partly on its reasoning capacity.

\begin{table}[htbp]
\centering
\caption{MER performance of Qwen3.5-35B-A3B~\cite{qwen35_35b_a3b} using the \textit{Base Prompt} on SMIC, CASME~II, and SAMM. Values are averages over three runs and are reported as percentages (\%).}
\label{tab:smaller_llm}
\small
\setlength{\tabcolsep}{5pt}
\renewcommand{\arraystretch}{1.1}
\begin{tabular}{lccc}
\toprule
\textbf{Dataset} & \textbf{ACC} & \textbf{UF1} & \textbf{UAR} \\
\midrule
SMIC     & 54.88 & 54.60 & 55.65 \\
CASME II & 79.08 & 78.64 & 81.70 \\
SAMM     & 58.40 & 56.44 & 61.69 \\
\bottomrule
\end{tabular}
\end{table}

\subsection{Cross-dataset Evaluation on MMEW}
\label{app:cross_dataset_evaluation_mmew}

To evaluate whether \method generalizes to datasets distinct from the MEGC2019 Composite Database Evaluation setting~\cite{MEGC2019}, we conduct additional experiments on MMEW~\cite{MMEW}. MMEW differs from SMIC~\cite{SMIC}, CASME II~\cite{CASME_II}, and SAMM~\cite{Samm} in its subjects, recording conditions, and motion distributions, providing an external testbed for assessing the robustness of the proposed motion-to-language framework.

The MMEW distribution is included only for post-hoc analysis and was not used to select either threshold configuration before evaluation. We directly transfer two threshold configurations defined in the preceding experiments: the relaxed configuration used for SMIC and CASME II, and the strict configuration used for SAMM. Both configurations are evaluated on MMEW without further adjustment. We consider four frozen large-model backends: Qwen3.6-Plus~\cite{qwen36plus}, Qwen3-Max~\cite{qwen3max}, DeepSeek-V4-Pro~\cite{deepseek_v4}, and GPT-5.2~\cite{gpt52}. All four backends can process the structured motion evidence produced by \method.

\begin{table}[htbp]
\centering
\footnotesize
\setlength{\tabcolsep}{2pt}
\renewcommand{\arraystretch}{1.1}
\caption{Three-class MER results on MMEW. The relaxed and strict head-motion compensation configurations are transferred unchanged from SMIC/CASME II and SAMM, respectively. Direct visual prompting is reported only for Qwen3.6-Plus and GPT-5.2 because Qwen3-Max and DeepSeek-V4-Pro do not support image inputs.}
\label{tab:three_class_results_mmew}
\begin{tabular}{lccc}
\toprule
\textbf{Model} & \textbf{MMEW ACC} & \textbf{MMEW UF1} & \textbf{MMEW UAR} \\
\midrule
\multicolumn{4}{l}{\textit{Direct onset--apex input}} \\
\midrule
Qwen3.6-Plus    & 58.12\% & 51.48\% & 52.61\% \\
GPT-5.2         & 58.12\% & 49.36\% & 50.41\% \\
\midrule
\multicolumn{4}{l}{\textit{Full Prompt with relaxed threshold}} \\
\midrule
Qwen3.6-Plus    & 78.21\% & 75.41\% & 75.79\% \\
Qwen3-Max       & 76.07\% & 72.90\% & 73.71\% \\
DeepSeek-V4-Pro & 76.07\% & 72.30\% & 72.13\% \\
GPT-5.2         & 76.92\% & 73.61\% & 73.50\% \\
\midrule
\multicolumn{4}{l}{\textit{Full Prompt with strict threshold}} \\
\midrule
Qwen3.6-Plus    & 75.21\% & 71.86\% & 72.28\% \\
Qwen3-Max       & 73.08\% & 69.88\% & 70.75\% \\
DeepSeek-V4-Pro & 74.79\% & 71.32\% & 71.14\% \\
GPT-5.2         & 76.50\% & 73.32\% & 73.12\% \\
\bottomrule
\end{tabular}
\end{table}

As shown in Table~\ref{tab:three_class_results_mmew}, direct visual prompting yields limited performance on MMEW. For Qwen3.6-Plus, the relaxed \textit{Full Prompt} configuration improves UF1/UAR from \(51.48\%/52.61\%\) to \(75.41\%/75.79\%\), while the strict configuration achieves \(71.86\%/72.28\%\). Similarly, GPT-5.2 improves from \(49.36\%/50.41\%\) to \(73.61\%/73.50\%\) under the relaxed configuration and \(73.32\%/73.12\%\) under the strict configuration. Qwen3-Max and DeepSeek-V4-Pro, which cannot directly process onset--apex images, also yield consistent recognition performance from structured motion evidence alone.

The two transferred configurations produce consistently strong results across all four backends. The relaxed configuration performs better overall. As shown in Table~\ref{tab:motion_similarity}, the landmark-flow vector distributions of MMEW are closer to CASME II than to SAMM, which is consistent with the better performance of the relaxed configuration. More importantly, the method remains effective under different acquisition conditions without MMEW-specific prompt modification or parameter adjustment. These results support the external-dataset robustness and cross-backend applicability of the proposed structured motion representation and FACS-guided~\cite{public_safety1_FACS} reasoning module.

\subsection{Evaluation of Explanation Faithfulness}
\label{app:explanation_faithfulness}

To assess whether the generated explanations are grounded in the supplied motion measurements, we conduct an LLM-as-a-judge evaluation on CASME II~\cite{CASME_II}. We evaluate explanations generated by Qwen3.6-Plus~\cite{qwen36plus} using the \textit{Base Prompt}, thereby isolating the grounding provided by the structured motion representation without the explicit guided reasoning constraints included in the \textit{Full Prompt}. For each of the 145 samples, a higher-capacity judge model determines whether the motion-related claims in the explanation are supported by the corresponding structured evidence.

We employ four judge models from different model families: Qwen3.7-Plus~\cite{qwen3_7plus}, Qwen3.8-Max~\cite{qwen3_8max}, GLM-5.3~\cite{glm5_3}, and Kimi-K3~\cite{kimi_k3}. Each judge independently evaluates all samples without manual intervention. For judge \(J\), the faithfulness rate is defined as
\begin{equation}
S_J =
\frac{1}{N}
\sum_{i=1}^{N}
\mathbb{I}
\left[
J(E_i,R_i)=\mathrm{consistent}
\right],
\end{equation}
where \(E_i\) and \(R_i\) denote the structured motion evidence and generated explanation for sample \(i\), respectively, and \(N=145\).

\begin{table}[htbp]
\centering
\caption{LLM-as-a-judge evaluation of explanation faithfulness on CASME II. Explanations are generated by Qwen3.6-Plus~\cite{qwen36plus} using the \textit{Base Prompt}.}
\label{tab:explanation_faithfulness}
\small
\setlength{\tabcolsep}{4pt}
\renewcommand{\arraystretch}{1.1}
\begin{tabular}{lccc}
\toprule
\textbf{Judge Model}
& \textbf{Valid}
& \textbf{Consistent}
& \textbf{Faithfulness Rate} \\
\midrule
Qwen3.7-Plus~\cite{qwen3_7plus} & 145/145 & 142/145 & 97.93\% \\
Qwen3.8-Max~\cite{qwen3_8max}  & 145/145 & 140/145 & 96.55\% \\
GLM-5.3~\cite{glm5_3}      & 145/145 & 141/145 & 97.24\% \\
Kimi-K3~\cite{kimi_k3}      & 145/145 & 141/145 & 97.24\% \\
\midrule
Mean         & --      & --      & 97.24\% \\
\bottomrule
\end{tabular}
\end{table}

As shown in Table~\ref{tab:explanation_faithfulness}, all four judges successfully evaluate the complete set of 145 explanations and report faithfulness rates between \(96.55\%\) and \(97.93\%\), with an average of \(97.24\%\). The consistently high faithfulness rates across diverse judge models provide convergent evidence that the generated explanations are grounded in, and explicitly traceable to, the supplied region-level facial-motion measurements rather than constituting generic post-hoc rationales.

\subsection{Success and Failure Cases}

\textbf{Success Case.}
Figure~\ref{fig:example} compares three input and prompting strategies on a representative sample. With \method, the LLM correctly identifies the expression, while its generated rationale focuses on the dominant motion regions and their cross-region coordination. The resulting explanation explicitly references the provided region-level motion evidence.

Given the same structured motion evidence, \textit{Base Prompt} produces an incorrect prediction. Without explicit guidance for numerical--semantic alignment and facial-action coordination, the LLM misinterprets the relationship between regional movements and emotion categories. This comparison illustrates that the FACS-guided~\cite{public_safety1_FACS} reasoning module is important for organizing such evidence into a coherent decision.

Direct visual prompting with the onset--apex images yields the correct category in this example, but its explanation remains general and is only partially aligned with the localized facial movements. This observation suggests that a correct prediction does not necessarily imply that the reasoning is grounded in the relevant motion cues. By explicitly exposing region-level motion and guiding its interpretation, \method produces an explanation that is more explicitly traceable to the provided region-level motion evidence.

\begin{figure}[htbp]
\centering
\includegraphics[width=\columnwidth]{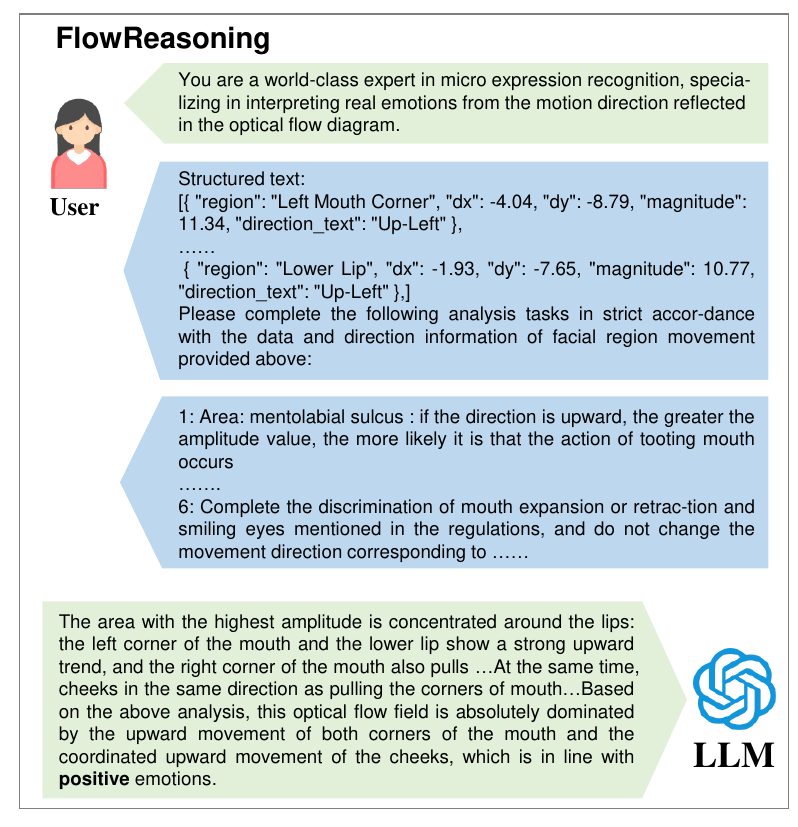}
\caption{A representative failure caused by ambiguous motion responses in spatially adjacent mouth regions.}
\label{fig:failure_example}
\end{figure}

\noindent\textbf{Failure Case.}
Figure~\ref{fig:failure_example} presents a representative failure of \method. The two strongest responses occur in spatially adjacent mouth regions: the left mouth corner has a magnitude of \(11.34\), while the lower lip has a magnitude of \(10.77\). Their similar strengths introduce ambiguity between smiling-related mouth-corner movement and lower-lip deformation.

Specifically, the upward-left movement of the left mouth corner may support a weak smiling pattern, whereas the similarly directed lower-lip movement may indicate pouting or another lip-related action. Because these cues are spatially close and comparable in magnitude, the generated rationale overemphasizes the mouth-corner evidence and extends it to an insufficiently supported pattern of coordinated cheek and bilateral mouth-corner movements, ultimately producing an incorrect \emph{Positive} prediction.

This case reveals a limitation of the current reasoning mechanism: when adjacent regions exhibit similarly strong but semantically conflicting responses, magnitude ranking and regional coordination may not provide sufficient evidence for reliable disambiguation. Future work could address this limitation through finer-grained ROI modeling and explicit uncertainty handling for competing facial-action interpretations.

\end{document}